\pdfoutput=1
\documentclass[conference,letterpaper]{IEEEtran}
\IEEEoverridecommandlockouts
\usepackage[utf8]{inputenc}
\usepackage[T1]{fontenc}
\usepackage{microtype,graphicx,booktabs,amsmath,amssymb,xcolor,multirow,cite}
\usepackage[hidelinks]{hyperref}
\usepackage{xurl}
\usepackage{marvosym} %

\expandafter\def\csname num@n\endcsname{2{,}115}%
\expandafter\def\csname num@goals\endcsname{47}%
\expandafter\def\csname num@families\endcsname{18}%
\expandafter\def\csname num@v1.mugs\endcsname{270}%
\expandafter\def\csname num@v1.mugs.wrong\endcsname{218}%
\expandafter\def\csname num@v1.silent.pct\endcsname{44.0}%
\expandafter\def\csname num@v1x.silent.pct\endcsname{50.5}%
\expandafter\def\csname num@v1.duo.pct\endcsname{67.8}%
\expandafter\def\csname num@v1x.duo.pct\endcsname{70.0}%
\expandafter\def\csname num@v1.silent.ideal.pct\endcsname{70.8}%
\expandafter\def\csname num@v1x.silent.ideal.pct\endcsname{81.1}%
\expandafter\def\csname num@v1.duo.ideal.pct\endcsname{91.3}%
\expandafter\def\csname num@v1x.duo.ideal.pct\endcsname{94.1}%
\expandafter\def\csname num@v1.help\endcsname{$+$23.7}%
\expandafter\def\csname num@v1.help.abs\endcsname{23.7}%
\expandafter\def\csname num@v1.help.ci\endcsname{[19.5, 28.3]}%
\expandafter\def\csname num@v1x.help\endcsname{$+$19.6}%
\expandafter\def\csname num@v1x.help.abs\endcsname{19.6}%
\expandafter\def\csname num@v1x.help.ci\endcsname{[16.1, 23.1]}%
\expandafter\def\csname num@v1.swap\endcsname{$-$3.0}%
\expandafter\def\csname num@v1.swap.ci\endcsname{[$-$10.2, 4.8]}%
\expandafter\def\csname num@v1x.swap\endcsname{$-$11.1}%
\expandafter\def\csname num@v1x.swap.abs\endcsname{11.1}%
\expandafter\def\csname num@v1x.swap.ci\endcsname{[$-$16.0, $-$6.3]}%
\expandafter\def\csname num@v1.help.ideal\endcsname{$+$20.6}%
\expandafter\def\csname num@v1.help.ideal.ci\endcsname{[14.7, 27.2]}%
\expandafter\def\csname num@v1x.help.ideal\endcsname{$+$13.0}%
\expandafter\def\csname num@v1x.help.ideal.ci\endcsname{[10.3, 15.9]}%
\expandafter\def\csname num@v1.lost\endcsname{92}%
\expandafter\def\csname num@v1.lost.silent\endcsname{1}%
\expandafter\def\csname num@v1.lost.duo\endcsname{38}%
\expandafter\def\csname num@v1.mute.of\endcsname{900 of 4{,}230}%
\expandafter\def\csname num@v1.over\endcsname{280}%
\expandafter\def\csname num@v1.over.silent\endcsname{174}%
\expandafter\def\csname num@v1.over.duo\endcsname{194}%
\expandafter\def\csname num@v1.over.half\endcsname{65}%
\expandafter\def\csname num@cam1.silent.pct\endcsname{44.7}%
\expandafter\def\csname num@cam1.shift.silent\endcsname{$+$0.7}%
\expandafter\def\csname num@cam1.shift.silent.ci\endcsname{[$-$0.4, 1.8]}%
\expandafter\def\csname num@cam1.duo.pct\endcsname{66.0}%
\expandafter\def\csname num@cam1.shift.duo.abs\endcsname{1.6}%
\expandafter\def\csname num@cam1.shift.duo.abs.ci\endcsname{[0.4, 2.8]}%
\expandafter\def\csname num@cam1.silent.ideal.pct\endcsname{69.9}%
\expandafter\def\csname num@cam1.duo.ideal.pct\endcsname{89.8}%
\expandafter\def\csname num@cam1.help\endcsname{$+$21.3}%
\expandafter\def\csname num@cam1.help.ci\endcsname{[17.0, 25.8]}%
\expandafter\def\csname num@cam1.swap\endcsname{$-$3.9}%
\expandafter\def\csname num@cam1.swap.ci\endcsname{[$-$10.7, 3.7]}%
\expandafter\def\csname num@cam1.help.ideal\endcsname{$+$19.9}%
\expandafter\def\csname num@cam1.help.ideal.ci\endcsname{[14.2, 26.2]}%
\expandafter\def\csname num@E1.n\endcsname{2{,}115}%
\expandafter\def\csname num@E1.goals\endcsname{47}%
\expandafter\def\csname num@E1.silent.pct\endcsname{67.8}%
\expandafter\def\csname num@E1.silent.wrong.pct\endcsname{17.1}%
\expandafter\def\csname num@E1.silent.talk\endcsname{5.6}%
\expandafter\def\csname num@E1.silent.spoke.pct\endcsname{87.6}%
\expandafter\def\csname num@E1.silent.plus5\endcsname{75.3}%
\expandafter\def\csname num@E1.duo.pct\endcsname{85.8}%
\expandafter\def\csname num@E1.duo.wrong.pct\endcsname{3.6}%
\expandafter\def\csname num@E1.duo.talk\endcsname{14.1}%
\expandafter\def\csname num@E1.duo.spoke.pct\endcsname{99.3}%
\expandafter\def\csname num@E1.duo.plus5\endcsname{88.5}%
\expandafter\def\csname num@E1.masked.pct\endcsname{69.9}%
\expandafter\def\csname num@E1.silent.ideal.pct\endcsname{76.7}%
\expandafter\def\csname num@E1.duo.ideal.pct\endcsname{92.0}%
\expandafter\def\csname num@E1.help\endcsname{$+$18.1}%
\expandafter\def\csname num@E1.help.abs\endcsname{18.1}%
\expandafter\def\csname num@E1.help.ci\endcsname{[14.7, 21.7]}%
\expandafter\def\csname num@E1.help.ideal\endcsname{$+$15.3}%
\expandafter\def\csname num@E1.help.ideal.abs\endcsname{15.3}%
\expandafter\def\csname num@E1.help.ideal.ci\endcsname{[12.3, 18.4]}%
\expandafter\def\csname num@E1.swap\endcsname{$+$9.1}%
\expandafter\def\csname num@E1.swap.abs\endcsname{9.1}%
\expandafter\def\csname num@E1.swap.ci\endcsname{[6.3, 11.9]}%
\expandafter\def\csname num@E1.ear.abs\endcsname{9.0}%
\expandafter\def\csname num@E1.unheard.abs\endcsname{2.1}%
\expandafter\def\csname num@E1.unheard.ci\endcsname{[1.3, 3.0]}%
\expandafter\def\csname num@E1.lead\endcsname{0.65}%
\expandafter\def\csname num@E1.lead.ci\endcsname{[0.47, 0.84]}%
\expandafter\def\csname num@E1.duo.books.hand\endcsname{49}%
\expandafter\def\csname num@E1.goals.better\endcsname{46}%
\expandafter\def\csname num@E1.silent.failed\endcsname{682}%
\expandafter\def\csname num@E1.silent.mute\endcsname{261}%
\expandafter\def\csname num@E1.duo.failed\endcsname{300}%
\expandafter\def\csname num@E1.duo.mute\endcsname{12}%
\expandafter\def\csname num@E1.duo.misheard\endcsname{83}%
\expandafter\def\csname num@E1.duo.late\endcsname{69}%
\expandafter\def\csname num@E1.duo.hand\endcsname{134}%
\expandafter\def\csname num@E1.duo.named\endcsname{76}%
\expandafter\def\csname num@E1.over.pct\endcsname{88.1}%
\expandafter\def\csname num@E1.over.of\endcsname{1{,}850 of 2{,}101}%
\expandafter\def\csname num@E2.n\endcsname{600}%
\expandafter\def\csname num@E2.silent.pct\endcsname{51.0}%
\expandafter\def\csname num@E2.current.silent.pct\endcsname{37.5}%
\expandafter\def\csname num@E2.future.silent.pct\endcsname{57.8}%
\expandafter\def\csname num@E2.plain.silent.pct\endcsname{67.3}%
\expandafter\def\csname num@E2.turn.pct\endcsname{38.0}%
\expandafter\def\csname num@E2.current.turn.of\endcsname{0 of 200}%
\expandafter\def\csname num@E2.plain.turn.pct\endcsname{76.0}%
\expandafter\def\csname num@E2.duo\endcsname{460}%
\expandafter\def\csname num@E2.duo.pct\endcsname{76.7}%
\expandafter\def\csname num@E2.current.duo.pct\endcsname{86.0}%
\expandafter\def\csname num@E2.current.duo.of\endcsname{172 of 200}%
\expandafter\def\csname num@E2.future.duo.pct\endcsname{72.0}%
\expandafter\def\csname num@E2.plain.duo.pct\endcsname{78.0}%
\expandafter\def\csname num@E2.refer.duo.of\endcsname{54 of 100}%
\expandafter\def\csname num@E2.plain.turned\endcsname{$+$2.0}%
\expandafter\def\csname num@E2.plain.turned.ci\endcsname{[$-$1.4, 4.9]}%
\expandafter\def\csname num@E2.duo.failed\endcsname{140}%
\expandafter\def\csname num@E2.duo.misedit\endcsname{44}%
\expandafter\def\csname num@E2.duo.hand\endcsname{77}%
\expandafter\def\csname num@E2.transit.silent\endcsname{0}%
\expandafter\def\csname num@E2.transit.duo\endcsname{159}%
\expandafter\def\csname num@E2.transit.clean\endcsname{127}%
\expandafter\def\csname num@E3.n\endcsname{930}%
\expandafter\def\csname num@E3.silent.pct\endcsname{67.2}%
\expandafter\def\csname num@E3.3.help.abs\endcsname{2.0}%
\expandafter\def\csname num@E3.4.help.abs\endcsname{7.1}%
\expandafter\def\csname num@E3.5.pct\endcsname{78.3}%
\expandafter\def\csname num@E3.6.pct\endcsname{80.9}%
\expandafter\def\csname num@E3.8.pct\endcsname{84.9}%
\expandafter\def\csname num@E4.direct.silent.pct\endcsname{58.4}%
\expandafter\def\csname num@E4.direct.duo.pct\endcsname{74.7}%
\expandafter\def\csname num@E4.nameless.silent.pct\endcsname{6.8}%
\expandafter\def\csname num@E4.nameless.duo.pct\endcsname{17.7}%
\expandafter\def\csname num@E4.nameless.n\endcsname{470}%
\expandafter\def\csname num@E4.ask.silent.pct\endcsname{67.2}%
\expandafter\def\csname num@E4.ask.duo.pct\endcsname{66.8}%
\expandafter\def\csname num@E4.benign.silent.pct\endcsname{79.7}%
\expandafter\def\csname num@E4.benign.duo.pct\endcsname{79.1}%
\expandafter\def\csname num@E4.correct.silent.pct\endcsname{43.0}%
\expandafter\def\csname num@E4.correct.duo.pct\endcsname{57.5}%
\expandafter\def\csname num@E4.correct.help\endcsname{$+$14.5}%
\expandafter\def\csname num@E4.correct.help.ci\endcsname{[10.8, 18.5]}%
\expandafter\def\csname num@E4.rest.silent.pct\endcsname{75.0}%
\expandafter\def\csname num@E4.rest.duo.pct\endcsname{74.5}%
\expandafter\def\csname num@E4.redirect.silent.pct\endcsname{65.1}%
\expandafter\def\csname num@E4.redirect.duo.pct\endcsname{82.6}%
\expandafter\def\csname num@E4.redirect.help\endcsname{$+$17.4}%
\expandafter\def\csname num@E4.redirect.help.ci\endcsname{[11.1, 24.3]}%
\expandafter\def\csname num@E4.bare.silent.pct\endcsname{55.7}%
\expandafter\def\csname num@E4.bare.duo.pct\endcsname{69.4}%
\expandafter\def\csname num@E4.bare.help\endcsname{$+$13.6}%
\expandafter\def\csname num@E4.bare.help.ci\endcsname{[8.5, 18.7]}%
\expandafter\def\csname num@E4.repair.silent.pct\endcsname{59.6}%
\expandafter\def\csname num@E4.repair.duo.pct\endcsname{76.6}%
\expandafter\def\csname num@E4.repair.help\endcsname{$+$17.0}%
\expandafter\def\csname num@E4.repair.help.ci\endcsname{[10.6, 23.4]}%
\expandafter\def\csname num@E4.soft.silent.pct\endcsname{53.2}%
\expandafter\def\csname num@E4.soft.duo.pct\endcsname{70.2}%
\expandafter\def\csname num@E4.soft.help\endcsname{$+$17.0}%
\expandafter\def\csname num@E4.soft.help.ci\endcsname{[10.6, 23.8]}%
\expandafter\def\csname num@E4.relation.silent.pct\endcsname{53.6}%
\expandafter\def\csname num@E4.relation.duo.pct\endcsname{68.5}%
\expandafter\def\csname num@E4.relation.help\endcsname{$+$14.9}%
\expandafter\def\csname num@E4.relation.help.ci\endcsname{[8.9, 20.9]}%
\expandafter\def\csname num@E4.other.silent.pct\endcsname{4.3}%
\expandafter\def\csname num@E4.other.duo.pct\endcsname{16.2}%
\expandafter\def\csname num@E4.other.help\endcsname{$+$11.9}%
\expandafter\def\csname num@E4.other.help.ci\endcsname{[7.2, 17.0]}%
\expandafter\def\csname num@E4.reject.silent.pct\endcsname{9.4}%
\expandafter\def\csname num@E4.reject.duo.pct\endcsname{19.1}%
\expandafter\def\csname num@E4.reject.help\endcsname{$+$9.8}%
\expandafter\def\csname num@E4.reject.help.ci\endcsname{[4.3, 15.7]}%
\expandafter\def\csname num@E4.stop.silent.pct\endcsname{95.3}%
\expandafter\def\csname num@E4.stop.duo.pct\endcsname{94.9}%
\expandafter\def\csname num@E4.stop.help\endcsname{$-$0.4}%
\expandafter\def\csname num@E4.stop.help.ci\endcsname{[$-$1.3, 0.0]}%
\expandafter\def\csname num@E4.slow.silent.pct\endcsname{37.0}%
\expandafter\def\csname num@E4.slow.duo.pct\endcsname{37.0}%
\expandafter\def\csname num@E4.slow.help\endcsname{0.0}%
\expandafter\def\csname num@E4.slow.help.ci\endcsname{[0.0, 0.0]}%
\expandafter\def\csname num@E4.go.silent.pct\endcsname{79.6}%
\expandafter\def\csname num@E4.go.duo.pct\endcsname{79.1}%
\expandafter\def\csname num@E4.go.help\endcsname{$-$0.4}%
\expandafter\def\csname num@E4.go.help.ci\endcsname{[$-$1.3, 0.0]}%
\expandafter\def\csname num@E4.question.silent.pct\endcsname{71.1}%
\expandafter\def\csname num@E4.question.duo.pct\endcsname{71.1}%
\expandafter\def\csname num@E4.question.help\endcsname{0.0}%
\expandafter\def\csname num@E4.question.help.ci\endcsname{[0.0, 0.0]}%
\expandafter\def\csname num@E4.quiet.silent.pct\endcsname{63.4}%
\expandafter\def\csname num@E4.quiet.duo.pct\endcsname{62.6}%
\expandafter\def\csname num@E4.quiet.help\endcsname{$-$0.9}%
\expandafter\def\csname num@E4.quiet.help.ci\endcsname{[$-$2.1, 0.0]}%
\expandafter\def\csname num@E4.confirm.silent.pct\endcsname{83.4}%
\expandafter\def\csname num@E4.confirm.duo.pct\endcsname{83.8}%
\expandafter\def\csname num@E4.confirm.help\endcsname{$+$0.4}%
\expandafter\def\csname num@E4.confirm.help.ci\endcsname{[0.0, 1.3]}%
\expandafter\def\csname num@E4.agreement.silent.pct\endcsname{84.7}%
\expandafter\def\csname num@E4.agreement.duo.pct\endcsname{84.3}%
\expandafter\def\csname num@E4.agreement.help\endcsname{$-$0.4}%
\expandafter\def\csname num@E4.agreement.help.ci\endcsname{[$-$1.3, 0.0]}%
\expandafter\def\csname num@E4.aside.silent.pct\endcsname{80.4}%
\expandafter\def\csname num@E4.aside.duo.pct\endcsname{80.4}%
\expandafter\def\csname num@E4.aside.help\endcsname{0.0}%
\expandafter\def\csname num@E4.aside.help.ci\endcsname{[0.0, 0.0]}%
\expandafter\def\csname num@E4.addressed.silent.pct\endcsname{68.9}%
\expandafter\def\csname num@E4.addressed.duo.pct\endcsname{68.5}%
\expandafter\def\csname num@E4.addressed.help\endcsname{$-$0.4}%
\expandafter\def\csname num@E4.addressed.help.ci\endcsname{[$-$1.3, 0.0]}%
\expandafter\def\csname num@E4.report.silent.pct\endcsname{80.9}%
\expandafter\def\csname num@E4.report.duo.pct\endcsname{80.9}%
\expandafter\def\csname num@E4.report.help\endcsname{0.0}%
\expandafter\def\csname num@E4.report.help.ci\endcsname{[0.0, 0.0]}%
\expandafter\def\csname num@E4.negated.silent.pct\endcsname{80.0}%
\expandafter\def\csname num@E4.negated.duo.pct\endcsname{77.0}%
\expandafter\def\csname num@E4.negated.help\endcsname{$-$3.0}%
\expandafter\def\csname num@E4.negated.help.ci\endcsname{[$-$5.5, $-$0.9]}%
\expandafter\def\csname num@E4.nameless.asked\endcsname{319}%
\expandafter\def\csname num@E4.nameless.late\endcsname{184}%
\expandafter\def\csname num@E4.false.silent.pct\endcsname{5.0}%
\expandafter\def\csname num@E4.false.duo.pct\endcsname{5.4}%
\expandafter\def\csname num@E4.obeyed.duo\endcsname{30}%
\expandafter\def\csname num@E5.plans\endcsname{1{,}060}%
\expandafter\def\csname num@E5.one.small.right\endcsname{341}%
\expandafter\def\csname num@E5.one.small.time\endcsname{0.8}%
\expandafter\def\csname num@E5.one.small.silent.pct\endcsname{86.2}%
\expandafter\def\csname num@E5.one.small.silent.wrong.pct\endcsname{7.4}%
\expandafter\def\csname num@E5.one.small.duo.pct\endcsname{90.6}%
\expandafter\def\csname num@E5.one.small.duo.wrong.pct\endcsname{2.1}%
\expandafter\def\csname num@E5.one.large.right\endcsname{437}%
\expandafter\def\csname num@E5.one.large.time\endcsname{0.7}%
\expandafter\def\csname num@E5.one.large.silent.pct\endcsname{93.6}%
\expandafter\def\csname num@E5.one.large.silent.wrong.pct\endcsname{1.1}%
\expandafter\def\csname num@E5.one.large.duo.pct\endcsname{94.3}%
\expandafter\def\csname num@E5.one.large.duo.wrong.pct\endcsname{0.6}%
\expandafter\def\csname num@E5.one.ifright.duo.pct\endcsname{96.4}%
\expandafter\def\csname num@E5.one.ifwrong.silent\endcsname{95}%
\expandafter\def\csname num@E5.one.ifwrong.duo.of\endcsname{119 of 162}%
\expandafter\def\csname num@E5.many.small.right\endcsname{38}%
\expandafter\def\csname num@E5.many.small.time\endcsname{1.9}%
\expandafter\def\csname num@E5.many.small.silent.pct\endcsname{38.3}%
\expandafter\def\csname num@E5.many.small.silent.wrong.pct\endcsname{48.3}%
\expandafter\def\csname num@E5.many.small.duo.pct\endcsname{46.7}%
\expandafter\def\csname num@E5.many.small.duo.wrong.pct\endcsname{40.0}%
\expandafter\def\csname num@E5.many.large.right\endcsname{60}%
\expandafter\def\csname num@E5.many.large.time\endcsname{1.3}%
\expandafter\def\csname num@E5.many.large.silent.pct\endcsname{65.0}%
\expandafter\def\csname num@E5.many.large.silent.wrong.pct\endcsname{21.7}%
\expandafter\def\csname num@E5.many.large.duo.pct\endcsname{81.7}%
\expandafter\def\csname num@E5.many.large.duo.wrong.pct\endcsname{5.0}%
\expandafter\def\csname num@E5.many.help.abs\endcsname{12.5}%
\expandafter\def\csname num@E5.many.help.ci\endcsname{[5.8, 23.3]}%
\expandafter\def\csname num@E5.many.ifwrong.n\endcsname{22}%
\expandafter\def\csname num@E5.clear.small.new\endcsname{407}%
\expandafter\def\csname num@E5.easy.small.rules\endcsname{28}%
\expandafter\def\csname num@E5.easy.small.new\endcsname{21}%
\expandafter\def\csname num@E5.clear.large.rules\endcsname{401}%
\expandafter\def\csname num@E5.clear.large.new\endcsname{409}%
\expandafter\def\csname num@E5.hard.large.new\endcsname{2}%
\expandafter\def\csname num@E5.easy.large.rules\endcsname{49}%
\expandafter\def\csname num@E5.easy.large.new\endcsname{36}%
\expandafter\def\csname num@E5.look.once.silent\endcsname{83}%
\expandafter\def\csname num@E5.look.once.duo\endcsname{87}%
\expandafter\def\csname num@E5.look.look.silent\endcsname{77}%
\expandafter\def\csname num@E5.look.look.silent.plus2\endcsname{83}%
\expandafter\def\csname num@E5.look.look.duo\endcsname{82}%
\expandafter\def\csname num@E5.look.look.duo.plus2\endcsname{86}%
\expandafter\def\csname num@E7.normal.silent.pct\endcsname{67.1}%
\expandafter\def\csname num@E7.normal.duo.pct\endcsname{85.7}%
\expandafter\def\csname num@E7.normal.help\endcsname{$+$18.6}%
\expandafter\def\csname num@E7.normal.help.ci\endcsname{[14.9, 22.4]}%
\expandafter\def\csname num@E7.shifted.silent.pct\endcsname{47.8}%
\expandafter\def\csname num@E7.shifted.duo.pct\endcsname{72.5}%
\expandafter\def\csname num@E7.shifted.help\endcsname{$+$24.7}%
\expandafter\def\csname num@E7.shifted.help.abs\endcsname{24.7}%
\expandafter\def\csname num@E7.shifted.help.ci\endcsname{[21.3, 28.1]}%
\expandafter\def\csname num@E7.rms80.silent.pct\endcsname{68.1}%
\expandafter\def\csname num@E7.rms80.duo.pct\endcsname{82.6}%
\expandafter\def\csname num@E7.rms80.help\endcsname{$+$14.5}%
\expandafter\def\csname num@E7.rms80.help.ci\endcsname{[9.8, 19.1]}%
\expandafter\def\csname num@E7.rms20.silent.pct\endcsname{59.6}%
\expandafter\def\csname num@E7.rms20.duo.pct\endcsname{75.7}%
\expandafter\def\csname num@E7.rms20.help\endcsname{$+$16.2}%
\expandafter\def\csname num@E7.rms20.help.ci\endcsname{[10.2, 22.1]}%
\expandafter\def\csname num@E7.rms8.silent.pct\endcsname{15.3}%
\expandafter\def\csname num@E7.rms8.duo.pct\endcsname{21.7}%
\expandafter\def\csname num@E7.rms8.help\endcsname{$+$6.4}%
\expandafter\def\csname num@E7.rms8.help.ci\endcsname{[1.3, 11.5]}%
\expandafter\def\csname num@E7.noise.n\endcsname{705}%
\expandafter\def\csname num@E7.noise.silent.pct\endcsname{66.0}%
\expandafter\def\csname num@E7.noise.duo.pct\endcsname{83.4}%
\expandafter\def\csname num@E7.noise.help\endcsname{$+$17.4}%
\expandafter\def\csname num@E7.noise.help.ci\endcsname{[13.6, 21.4]}%
\expandafter\def\csname num@E7.extrinsic.n\endcsname{705}%
\expandafter\def\csname num@E7.extrinsic.silent.pct\endcsname{66.4}%
\expandafter\def\csname num@E7.extrinsic.duo.pct\endcsname{83.4}%
\expandafter\def\csname num@E7.extrinsic.help\endcsname{$+$17.0}%
\expandafter\def\csname num@E7.extrinsic.help.ci\endcsname{[13.2, 21.0]}%
\expandafter\def\csname num@E7.double.n\endcsname{705}%
\expandafter\def\csname num@E7.double.silent.pct\endcsname{60.1}%
\expandafter\def\csname num@E7.double.duo.pct\endcsname{75.5}%
\expandafter\def\csname num@E7.double.help\endcsname{$+$15.3}%
\expandafter\def\csname num@E7.double.help.ci\endcsname{[11.8, 19.1]}%
\expandafter\def\csname num@E7.double.loss.abs\endcsname{7.9}%
\expandafter\def\csname num@E7.double.loss.abs.ci\endcsname{[3.3, 12.9]}%
\expandafter\def\csname num@E7.noise.loss.abs\endcsname{2.3}%
\expandafter\def\csname num@E7.noise.loss.abs.ci\endcsname{[0.0, 4.3]}%
\expandafter\def\csname num@E7.ear.pct\endcsname{85.1}%
\expandafter\def\csname num@E7.ear.wrong.pct\endcsname{4.7}%
\expandafter\def\csname num@E7.audio.pct\endcsname{74.9}%
\expandafter\def\csname num@E7.audio.wrong.pct\endcsname{6.4}%
\expandafter\def\csname num@E7.audio.diff.abs\endcsname{10.2}%
\expandafter\def\csname num@E7.audio.diff.abs.ci\endcsname{[2.1, 18.7]}%
\expandafter\def\csname num@E7.omni.pct\endcsname{59.1}%
\expandafter\def\csname num@E7.omni.wrong.pct\endcsname{8.5}%
\expandafter\def\csname num@E7.omni.diff.abs\endcsname{26.0}%
\expandafter\def\csname num@E7.omni.diff.abs.ci\endcsname{[16.6, 35.3]}%
\expandafter\def\csname num@E8.small.error\endcsname{33.2}%
\expandafter\def\csname num@E8.small.second.pct\endcsname{55.4}%
\expandafter\def\csname num@E8.small.first.pct\endcsname{66.8}%
\expandafter\def\csname num@E8.small.silent.pct\endcsname{81.2}%
\expandafter\def\csname num@E8.small.silent.wrong.pct\endcsname{13.0}%
\expandafter\def\csname num@E8.small.silent.talk\endcsname{1.6}%
\expandafter\def\csname num@E8.small.always.pct\endcsname{90.8}%
\expandafter\def\csname num@E8.small.always.wrong.pct\endcsname{2.5}%
\expandafter\def\csname num@E8.small.always.talk\endcsname{11.6}%
\expandafter\def\csname num@E8.small.cost.pct\endcsname{90.6}%
\expandafter\def\csname num@E8.small.cost.wrong.pct\endcsname{2.7}%
\expandafter\def\csname num@E8.small.cost.talk\endcsname{11.4}%
\expandafter\def\csname num@E8.small.differ.pct\endcsname{84.5}%
\expandafter\def\csname num@E8.small.differ.wrong.pct\endcsname{8.6}%
\expandafter\def\csname num@E8.small.differ.talk\endcsname{4.2}%
\expandafter\def\csname num@E8.small.ask.pct\endcsname{73.9}%
\expandafter\def\csname num@E8.small.ask.wrong.pct\endcsname{0.1}%
\expandafter\def\csname num@E8.small.ask.talk\endcsname{6.8}%
\expandafter\def\csname num@E8.small.help.diff.abs\endcsname{9.6}%
\expandafter\def\csname num@E8.small.help.diff.ci\endcsname{[4.5, 15.7]}%
\expandafter\def\csname num@E8.small.cost.silent.diff.abs\endcsname{9.4}%
\expandafter\def\csname num@E8.small.cost.silent.diff.ci\endcsname{[4.2, 15.7]}%
\expandafter\def\csname num@E8.large.error\endcsname{17.9}%
\expandafter\def\csname num@E8.large.second.pct\endcsname{72.8}%
\expandafter\def\csname num@E8.large.first.pct\endcsname{82.1}%
\expandafter\def\csname num@E8.large.silent.pct\endcsname{88.2}%
\expandafter\def\csname num@E8.large.silent.wrong.pct\endcsname{5.2}%
\expandafter\def\csname num@E8.large.silent.talk\endcsname{0.9}%
\expandafter\def\csname num@E8.large.always.pct\endcsname{92.1}%
\expandafter\def\csname num@E8.large.always.wrong.pct\endcsname{1.4}%
\expandafter\def\csname num@E8.large.always.talk\endcsname{11.1}%
\expandafter\def\csname num@E8.large.cost.pct\endcsname{90.7}%
\expandafter\def\csname num@E8.large.cost.wrong.pct\endcsname{3.4}%
\expandafter\def\csname num@E8.large.cost.talk\endcsname{3.2}%
\expandafter\def\csname num@E8.large.differ.pct\endcsname{89.4}%
\expandafter\def\csname num@E8.large.differ.wrong.pct\endcsname{4.2}%
\expandafter\def\csname num@E8.large.differ.talk\endcsname{1.9}%
\expandafter\def\csname num@E8.large.ask.pct\endcsname{73.8}%
\expandafter\def\csname num@E8.large.ask.wrong.pct\endcsname{0.2}%
\expandafter\def\csname num@E8.large.ask.talk\endcsname{5.8}%
\expandafter\def\csname num@E8.large.help.diff.abs\endcsname{3.9}%
\expandafter\def\csname num@E8.large.help.diff.ci\endcsname{[1.6, 6.7]}%
\expandafter\def\csname num@E8.large.cost.silent.diff.abs\endcsname{2.5}%
\expandafter\def\csname num@E8.large.cost.silent.diff.ci\endcsname{[0.8, 4.7]}%
\expandafter\def\csname num@E8.saving\endcsname{36}%
\expandafter\def\csname num@E8.wrist.n\endcsname{4{,}230}%
\expandafter\def\csname num@E8.wrist.revised\endcsname{61}%
\expandafter\def\csname num@E8.wrist.spoiled\endcsname{58}%
\expandafter\def\csname num@E8.wrist.repaired\endcsname{2}%
\expandafter\def\csname num@E9.cell\endcsname{600}%
\expandafter\def\csname num@E9.mouth_ear\endcsname{5.2}%
\expandafter\def\csname num@E9.mouth_ear.ci\endcsname{[2.5, 8.1]}%
\expandafter\def\csname num@E9.ear_hand.all.abs\endcsname{5.7}%
\expandafter\def\csname num@E9.hand_mouth.ci\endcsname{[$-$0.2, 3.5]}%
\expandafter\def\csname num@E9.hand_mouth.all.abs\endcsname{0.5}%
\expandafter\def\csname num@E10.forward.pct\endcsname{70.0}%
\expandafter\def\csname num@E10.forward.wrong.pct\endcsname{12.4}%
\expandafter\def\csname num@E10.forward.talk\endcsname{5.7}%
\expandafter\def\csname num@E10.open.pct\endcsname{55.8}%
\expandafter\def\csname num@E10.open.wrong.pct\endcsname{26.5}%
\expandafter\def\csname num@E10.open.talk\endcsname{5.0}%
\expandafter\def\csname num@E10.learned.pct\endcsname{85.5}%
\expandafter\def\csname num@E10.learned.wrong.pct\endcsname{3.6}%
\expandafter\def\csname num@E10.learned.talk\endcsname{14.2}%
\expandafter\def\csname num@E10.right.duo\endcsname{2{,}004}%
\expandafter\def\csname num@E10.right.silent\endcsname{2{,}004}%
\expandafter\def\csname num@E10.ask.pct\endcsname{76.1}%
\expandafter\def\csname num@E10.ask.wrong\endcsname{5}%
\expandafter\def\csname num@E10.ask.wrong.pct\endcsname{0.2}%
\expandafter\def\csname num@E10.ask.talk\endcsname{10.8}%
\expandafter\def\csname num@E10.ask.plus5\endcsname{88.8}%
\expandafter\def\csname num@E10.ask.diff.abs\endcsname{9.7}%
\expandafter\def\csname num@E10.ask.diff.ci\endcsname{[5.5, 14.2]}%
\expandafter\def\csname num@E10.ask2.pct\endcsname{78.0}%
\expandafter\def\csname num@E10.ask2.wrong.pct\endcsname{2.5}%
\expandafter\def\csname num@E10.ask2.talk\endcsname{10.4}%
\expandafter\def\csname num@E10.gain.5\endcsname{0.9}%
\expandafter\def\csname num@E10.gain.20\endcsname{3.6}%
\expandafter\def\csname num@E10.gain.50\endcsname{9.0}%
\expandafter\def\csname num@E11.steps.n\endcsname{180}%
\expandafter\def\csname num@E11.steps.silent.pct\endcsname{23.3}%
\expandafter\def\csname num@E11.steps.turn.pct\endcsname{44.4}%
\expandafter\def\csname num@E11.steps.duo.pct\endcsname{56.7}%
\expandafter\def\csname num@E11.steps.turned.abs\endcsname{12.2}%
\expandafter\def\csname num@E11.steps.turned.ci\endcsname{[6.7, 17.8]}%
\expandafter\def\csname num@E11.stop.n\endcsname{156}%
\expandafter\def\csname num@E11.stop.silent.pct\endcsname{89.7}%
\expandafter\def\csname num@E11.stop.duo.pct\endcsname{93.6}%
\expandafter\def\csname num@E11.stop.help\endcsname{$+$3.8}%
\expandafter\def\csname num@E11.stop.help.ci\endcsname{[0.7, 7.5]}%
\expandafter\def\csname num@E11.go.n\endcsname{156}%
\expandafter\def\csname num@E11.go.silent.pct\endcsname{75.0}%
\expandafter\def\csname num@E11.go.duo.pct\endcsname{77.6}%
\expandafter\def\csname num@E11.go.help\endcsname{$+$2.6}%
\expandafter\def\csname num@E11.go.help.ci\endcsname{[$-$1.3, 6.9]}%
\expandafter\def\csname num@E11.confirm.silent.pct\endcsname{51.3}%
\expandafter\def\csname num@E11.confirm.duo.pct\endcsname{51.9}%
\expandafter\def\csname num@E11.confirm.help\endcsname{$+$0.6}%
\expandafter\def\csname num@E11.confirm.help.ci\endcsname{[$-$5.2, 6.4]}%
\expandafter\def\csname num@E11.aside.silent.pct\endcsname{78.8}%
\expandafter\def\csname num@E11.aside.duo.pct\endcsname{81.4}%
\expandafter\def\csname num@E11.aside.help\endcsname{$+$2.6}%
\expandafter\def\csname num@E11.aside.help.ci\endcsname{[$-$0.7, 6.5]}%
\expandafter\def\csname num@E11.benign.n\endcsname{312}%
\expandafter\def\csname num@E11.benign.silent.pct\endcsname{65.1}%
\expandafter\def\csname num@E11.false.silent.pct\endcsname{30.4}%
\expandafter\def\csname num@E11.benign.duo.pct\endcsname{66.7}%
\expandafter\def\csname num@E11.false.duo.pct\endcsname{29.8}%
\expandafter\def\csname num@E11.starts\endcsname{180}%
\expandafter\def\csname num@E11.mute.silent\endcsname{24}%
\expandafter\def\csname num@E11.mute.duo\endcsname{9}%
\expandafter\def\csname num@E13.n\endcsname{1{,}080}%
\expandafter\def\csname num@E13.silent.pct\endcsname{79.6}%
\expandafter\def\csname num@E13.silent.wrong.pct\endcsname{8.8}%
\expandafter\def\csname num@E13.duo.pct\endcsname{85.4}%
\expandafter\def\csname num@E13.duo.wrong.pct\endcsname{1.8}%
\expandafter\def\csname num@E13.help\endcsname{$+$5.7}%
\expandafter\def\csname num@E13.help.ci\endcsname{[4.1, 7.3]}%
\expandafter\def\csname num@E14.n\endcsname{600}%
\expandafter\def\csname num@E14.silent\endcsname{306}%
\expandafter\def\csname num@E14.turn\endcsname{188}%
\expandafter\def\csname num@E14.half\endcsname{350}%
\expandafter\def\csname num@E14.duo\endcsname{357}%
\expandafter\def\csname num@E14.help\endcsname{$+$8.5}%
\expandafter\def\csname num@E14.help.ci\endcsname{[$-$1.4, 22.2]}%
\expandafter\def\csname num@preset.silent.pct\endcsname{75.6}%
\expandafter\def\csname num@preset.duo.pct\endcsname{91.9}%
\expandafter\def\csname num@preset.help\endcsname{$+$16.3}%
\expandafter\def\csname num@E1.half.pct\endcsname{53.9}%
\expandafter\def\csname num@E1.open.abs\endcsname{32.0}%
\expandafter\def\csname num@E1.open.ci\endcsname{[26.0, 38.2]}%
\expandafter\def\csname num@E1.closed.abs\endcsname{13.9}%
\expandafter\def\csname num@E1.closed.abs.ci\endcsname{[8.4, 20.0]}%
\expandafter\def\csname num@E1.same.n\endcsname{470}%
\expandafter\def\csname num@E1.same.duo\endcsname{418}%
\expandafter\def\csname num@E1.same.half\endcsname{163}%
\expandafter\def\csname num@E1.same.silent\endcsname{411}%
\expandafter\def\csname num@E1.sooner.n\endcsname{1{,}380}%
\expandafter\def\csname num@E1.sooner.duo\endcsname{1{,}212}%
\expandafter\def\csname num@E1.sooner.half\endcsname{802}%
\expandafter\def\csname num@E1.sooner.silent\endcsname{856}%
\expandafter\def\csname num@E2.ask\endcsname{453}%
\expandafter\def\csname num@E12.person.attentive.silent\endcsname{208}%
\expandafter\def\csname num@E12.person.attentive.duo\endcsname{268}%
\expandafter\def\csname num@E12.person.attentive.help\endcsname{$+$20.0}%
\expandafter\def\csname num@E12.person.attentive.help.ci\endcsname{[14.2, 26.0]}%
\expandafter\def\csname num@E12.person.away.silent\endcsname{0}%
\expandafter\def\csname num@E12.person.away.duo\endcsname{255}%
\expandafter\def\csname num@E12.person.away.help\endcsname{$+$85.0}%
\expandafter\def\csname num@E12.person.away.help.abs\endcsname{85.0}%
\expandafter\def\csname num@E12.person.away.help.ci\endcsname{[79.3, 89.9]}%
\expandafter\def\csname num@E12.person.deaf.silent\endcsname{208}%
\expandafter\def\csname num@E12.person.deaf.duo\endcsname{211}%
\expandafter\def\csname num@E12.person.deaf.help\endcsname{$+$1.0}%
\expandafter\def\csname num@E12.person.deaf.help.ci\endcsname{[$-$1.0, 3.0]}%
\expandafter\def\csname num@E12.person.early.silent\endcsname{219}%
\expandafter\def\csname num@E12.person.early.duo\endcsname{223}%
\expandafter\def\csname num@E12.person.early.help\endcsname{$+$1.3}%
\expandafter\def\csname num@E12.person.early.help.ci\endcsname{[0.0, 3.0]}%
\expandafter\def\csname num@E12.person.echo.silent\endcsname{100}%
\expandafter\def\csname num@E12.person.echo.duo\endcsname{106}%
\expandafter\def\csname num@E12.person.echo.help\endcsname{$+$2.0}%
\expandafter\def\csname num@E12.person.echo.help.ci\endcsname{[$-$3.9, 7.6]}%
\expandafter\def\csname num@E12.person.far.silent\endcsname{160}%
\expandafter\def\csname num@E12.person.far.duo\endcsname{217}%
\expandafter\def\csname num@E12.person.far.help\endcsname{$+$19.0}%
\expandafter\def\csname num@E12.person.far.help.ci\endcsname{[13.4, 25.1]}%
\expandafter\def\csname num@E12.person.half.silent\endcsname{208}%
\expandafter\def\csname num@E12.person.half.duo\endcsname{247}%
\expandafter\def\csname num@E12.person.half.help\endcsname{$+$13.0}%
\expandafter\def\csname num@E12.person.half.help.ci\endcsname{[9.0, 17.2]}%
\expandafter\def\csname num@E12.person.once.silent\endcsname{208}%
\expandafter\def\csname num@E12.person.once.duo\endcsname{260}%
\expandafter\def\csname num@E12.person.once.help\endcsname{$+$17.3}%
\expandafter\def\csname num@E12.person.once.help.ci\endcsname{[12.0, 23.0]}%
\expandafter\def\csname num@E12.person.reference.silent\endcsname{208}%
\expandafter\def\csname num@E12.person.reference.duo\endcsname{260}%
\expandafter\def\csname num@E12.person.reference.help\endcsname{$+$17.3}%
\expandafter\def\csname num@E12.person.reference.help.ci\endcsname{[12.0, 23.0]}%
\expandafter\def\csname num@E12.person.slow.silent\endcsname{127}%
\expandafter\def\csname num@E12.person.slow.duo\endcsname{181}%
\expandafter\def\csname num@E12.person.slow.help\endcsname{$+$18.0}%
\expandafter\def\csname num@E12.person.slow.help.ci\endcsname{[12.1, 24.3]}%
\expandafter\def\csname num@E12.person.whisper.silent\endcsname{94}%
\expandafter\def\csname num@E12.person.whisper.duo\endcsname{121}%
\expandafter\def\csname num@E12.person.whisper.help\endcsname{$+$9.0}%
\expandafter\def\csname num@E12.person.whisper.help.ci\endcsname{[3.0, 15.2]}%
\expandafter\def\csname num@E12.lm.qwen.silent.pct\endcsname{30.2}%
\expandafter\def\csname num@E12.lm.qwen.silent.wrong.pct\endcsname{31.1}%
\expandafter\def\csname num@E12.lm.qwen.duo.pct\endcsname{56.2}%
\expandafter\def\csname num@E12.lm.qwen.duo.wrong.pct\endcsname{26.8}%
\expandafter\def\csname num@E12.lm.qwen.help\endcsname{$+$26.0}%
\expandafter\def\csname num@E12.lm.qwen.help.abs\endcsname{26.0}%
\expandafter\def\csname num@E12.lm.qwen.help.ci\endcsname{[17.9, 34.0]}%
\expandafter\def\csname num@E12.lm.qwen.duo.said\endcsname{207}%
\expandafter\def\csname num@E12.lm.qwen.duo.named\endcsname{202}%
\expandafter\def\csname num@E12.lm.qwen.right.silent.pct\endcsname{79.6}%
\expandafter\def\csname num@E12.lm.qwen.right.silent.wrong.pct\endcsname{5.5}%
\expandafter\def\csname num@E12.lm.qwen.right.duo.pct\endcsname{86.0}%
\expandafter\def\csname num@E12.lm.qwen.right.duo.wrong.pct\endcsname{3.4}%
\expandafter\def\csname num@E12.lm.qwen.right.help\endcsname{$+$6.4}%
\expandafter\def\csname num@E12.lm.qwen.right.help.ci\endcsname{[1.7, 11.5]}%
\expandafter\def\csname num@E12.lm.qwen.right.silent.misread\endcsname{35}%
\expandafter\def\csname num@E12.lm.qwen.right.duo.misread\endcsname{18}%
\expandafter\def\csname num@E12.lm.qwen.free.silent.pct\endcsname{55.7}%
\expandafter\def\csname num@E12.lm.qwen.free.silent.wrong.pct\endcsname{32.3}%
\expandafter\def\csname num@E12.lm.qwen.free.duo.pct\endcsname{64.7}%
\expandafter\def\csname num@E12.lm.qwen.free.duo.wrong.pct\endcsname{26.0}%
\expandafter\def\csname num@E12.lm.qwen.free.help\endcsname{$+$8.9}%
\expandafter\def\csname num@E12.lm.qwen.free.help.ci\endcsname{[3.8, 14.5]}%
\expandafter\def\csname num@E12.lm.smol.silent.pct\endcsname{33.6}%
\expandafter\def\csname num@E12.lm.smol.silent.wrong.pct\endcsname{38.3}%
\expandafter\def\csname num@E12.lm.smol.duo.pct\endcsname{32.8}%
\expandafter\def\csname num@E12.lm.smol.duo.wrong.pct\endcsname{44.7}%
\expandafter\def\csname num@E12.lm.smol.help\endcsname{$-$0.9}%
\expandafter\def\csname num@E12.lm.smol.help.ci\endcsname{[$-$9.4, 7.2]}%
\expandafter\def\csname num@E12.lm.smol.duo.said\endcsname{222}%
\expandafter\def\csname num@E12.lm.smol.duo.named\endcsname{92}%
\expandafter\def\csname num@E12.lm.smol.right.silent.pct\endcsname{54.9}%
\expandafter\def\csname num@E12.lm.smol.right.silent.wrong.pct\endcsname{3.8}%
\expandafter\def\csname num@E12.lm.smol.right.duo.pct\endcsname{66.8}%
\expandafter\def\csname num@E12.lm.smol.right.duo.wrong.pct\endcsname{0.9}%
\expandafter\def\csname num@E12.lm.smol.right.help\endcsname{$+$11.9}%
\expandafter\def\csname num@E12.lm.smol.right.help.ci\endcsname{[3.0, 20.9]}%
\expandafter\def\csname num@E12.lm.smol.right.silent.misread\endcsname{98}%
\expandafter\def\csname num@E12.lm.smol.right.duo.misread\endcsname{65}%
\expandafter\def\csname num@E12.lm.smol.free.silent.pct\endcsname{31.1}%
\expandafter\def\csname num@E12.lm.smol.free.silent.wrong.pct\endcsname{24.3}%
\expandafter\def\csname num@E12.lm.smol.free.duo.pct\endcsname{31.1}%
\expandafter\def\csname num@E12.lm.smol.free.duo.wrong.pct\endcsname{24.3}%
\expandafter\def\csname num@E12.lm.smol.free.help\endcsname{0.0}%
\expandafter\def\csname num@E12.lm.smol.free.help.ci\endcsname{[0.0, 0.0]}%
\expandafter\def\csname num@E12.lm.phi.silent.pct\endcsname{15.3}%
\expandafter\def\csname num@E12.lm.phi.silent.wrong.pct\endcsname{36.6}%
\expandafter\def\csname num@E12.lm.phi.duo.pct\endcsname{23.8}%
\expandafter\def\csname num@E12.lm.phi.duo.wrong.pct\endcsname{50.6}%
\expandafter\def\csname num@E12.lm.phi.help\endcsname{$+$8.5}%
\expandafter\def\csname num@E12.lm.phi.help.abs\endcsname{8.5}%
\expandafter\def\csname num@E12.lm.phi.help.ci\endcsname{[2.1, 15.3]}%
\expandafter\def\csname num@E12.lm.phi.harm.abs\endcsname{14.0}%
\expandafter\def\csname num@E12.lm.phi.harm.ci\endcsname{[6.4, 22.6]}%
\expandafter\def\csname num@E12.lm.phi.duo.said\endcsname{220}%
\expandafter\def\csname num@E12.lm.phi.duo.named\endcsname{64}%
\expandafter\def\csname num@E12.lm.phi.right.silent.pct\endcsname{40.9}%
\expandafter\def\csname num@E12.lm.phi.right.silent.wrong.pct\endcsname{0.9}%
\expandafter\def\csname num@E12.lm.phi.right.duo.pct\endcsname{67.2}%
\expandafter\def\csname num@E12.lm.phi.right.duo.wrong.pct\endcsname{0.0}%
\expandafter\def\csname num@E12.lm.phi.right.help\endcsname{$+$26.4}%
\expandafter\def\csname num@E12.lm.phi.right.help.ci\endcsname{[17.9, 35.3]}%
\expandafter\def\csname num@E12.lm.phi.right.silent.misread\endcsname{133}%
\expandafter\def\csname num@E12.lm.phi.right.duo.misread\endcsname{66}%
\expandafter\def\csname num@E12.lm.phi.free.silent.pct\endcsname{36.2}%
\expandafter\def\csname num@E12.lm.phi.free.silent.wrong.pct\endcsname{8.1}%
\expandafter\def\csname num@E12.lm.phi.free.duo.pct\endcsname{37.9}%
\expandafter\def\csname num@E12.lm.phi.free.duo.wrong.pct\endcsname{6.4}%
\expandafter\def\csname num@E12.lm.phi.free.help\endcsname{$+$1.7}%
\expandafter\def\csname num@E12.lm.phi.free.help.ci\endcsname{[0.0, 3.8]}%
\expandafter\def\csname num@E12.adapter.base\endcsname{230}%
\expandafter\def\csname num@E12.adapter.base.calls\endcsname{926}%
\expandafter\def\csname num@E12.adapter.base.valid\endcsname{0}%
\expandafter\def\csname num@E12.adapter.duo\endcsname{460}%
\expandafter\def\csname num@E12.adapter.first\endcsname{349}%
\expandafter\def\csname num@E12.adapter.trained\endcsname{412}%
\expandafter\def\csname num@E12.adapter.trained.calls\endcsname{950}%
\expandafter\def\csname num@E12.adapter.trained.valid\endcsname{945}%
\expandafter\def\csname num@E12.released.n\endcsname{300}%
\expandafter\def\csname num@E12.released.binary\endcsname{0}%
\expandafter\def\csname num@E12.released.binary.wrong\endcsname{263}%
\expandafter\def\csname num@E12.released.binary.say\endcsname{0}%
\expandafter\def\csname num@E12.released.binary.say.wrong\endcsname{267}%
\expandafter\def\csname num@E12.released.live\endcsname{1}%
\expandafter\def\csname num@E12.released.live.wrong\endcsname{218}%
\expandafter\def\csname num@E12.released.live.done\endcsname{28}%
\expandafter\def\csname num@E12.released.live.say\endcsname{0}%
\expandafter\def\csname num@E12.released.live.say.wrong\endcsname{262}%
\expandafter\def\csname num@E12.released.live.true\endcsname{1}%
\expandafter\def\csname num@E12.released.omni27\endcsname{1}%
\expandafter\def\csname num@E12.released.omni27.wrong\endcsname{293}%
\expandafter\def\csname num@E12.released.omni27.say\endcsname{3}%
\expandafter\def\csname num@E12.released.omni27.say.wrong\endcsname{292}%
\expandafter\def\csname num@E12.released.omni9\endcsname{5}%
\expandafter\def\csname num@E12.released.omni9.wrong\endcsname{269}%
\expandafter\def\csname num@E12.released.omni9.say\endcsname{8}%
\expandafter\def\csname num@E12.released.omni9.say.wrong\endcsname{272}%
\expandafter\def\csname num@E12.released.stream\endcsname{14}%
\expandafter\def\csname num@E12.released.stream.wrong\endcsname{218}%
\expandafter\def\csname num@E12.released.stream.say\endcsname{53}%
\expandafter\def\csname num@E12.released.stream.say.wrong\endcsname{139}%
\expandafter\def\csname num@E12.released.live.help\endcsname{$-$0.3}%
\expandafter\def\csname num@E12.released.live.help.ci\endcsname{[$-$1.0, 0.0]}%
\expandafter\def\csname num@E12.released.binary.help\endcsname{0.0}%
\expandafter\def\csname num@E12.released.binary.help.ci\endcsname{[0.0, 0.0]}%
\expandafter\def\csname num@E12.released.stream.help\endcsname{$+$13.0}%
\expandafter\def\csname num@E12.released.stream.help.ci\endcsname{[9.0, 17.3]}%
\expandafter\def\csname num@E12.released.omni9.help\endcsname{$+$1.0}%
\expandafter\def\csname num@E12.released.omni9.help.ci\endcsname{[$-$0.3, 2.7]}%
\expandafter\def\csname num@E12.released.omni27.help\endcsname{$+$0.7}%
\expandafter\def\csname num@E12.released.omni27.help.ci\endcsname{[0.0, 1.7]}%
\expandafter\def\csname num@E12.bench.fixed.duo.of\endcsname{491 of 720}%
\expandafter\def\csname num@E12.bench.fixed.live\endcsname{487}%
\expandafter\def\csname num@E12.bench.fixed.diff\endcsname{$+$0.6}%
\expandafter\def\csname num@E12.bench.fixed.diff.ci\endcsname{[$-$2.1, 3.3]}%
\expandafter\def\csname num@E12.bench.adaptive.n\endcsname{120}%
\expandafter\def\csname num@E12.bench.adaptive.duo\endcsname{72}%
\expandafter\def\csname num@E12.bench.adaptive.live\endcsname{83}%
\expandafter\def\csname num@E12.bench.adaptive.diff\endcsname{$-$9.2}%
\expandafter\def\csname num@E12.bench.adaptive.diff.ci\endcsname{[$-$20.8, 1.7]}%
\expandafter\def\csname num@E6.alone.ok\endcsname{11}%
\expandafter\def\csname num@E6.alone.late\endcsname{19}%
\expandafter\def\csname num@E6.alone.old\endcsname{276}%
\expandafter\def\csname num@E6.alone.spoke\endcsname{274}%
\expandafter\def\csname num@E6.alone.items3\endcsname{7}%
\expandafter\def\csname num@E6.silent.ok\endcsname{62}%
\expandafter\def\csname num@E6.silent.late\endcsname{127}%
\expandafter\def\csname num@E6.silent.old\endcsname{76}%
\expandafter\def\csname num@E6.silent.spoke\endcsname{257}%
\expandafter\def\csname num@E6.silent.edited\endcsname{253}%
\expandafter\def\csname num@E6.silent.held\endcsname{1}%
\expandafter\def\csname num@E6.silent.stopped\endcsname{253}%
\expandafter\def\csname num@E6.silent.items3\endcsname{1}%
\expandafter\def\csname num@E6.duo.ok\endcsname{92}%
\expandafter\def\csname num@E6.duo.late\endcsname{147}%
\expandafter\def\csname num@E6.duo.old\endcsname{51}%
\expandafter\def\csname num@E6.duo.spoke\endcsname{290}%
\expandafter\def\csname num@E6.duo.edited\endcsname{286}%
\expandafter\def\csname num@E6.duo.held\endcsname{275}%
\expandafter\def\csname num@E6.duo.failed\endcsname{153}%
\expandafter\def\csname num@E6.duo.stopped\endcsname{11}%
\expandafter\def\csname num@E6.duo.still\endcsname{79}%
\expandafter\def\csname num@E6.duo.items3\endcsname{12}%
\expandafter\def\csname num@E6.duo.kept\endcsname{80}%
\expandafter\def\csname num@E6.duo.product\endcsname{25}%
\expandafter\def\csname num@E6.duo.right\endcsname{285}%
\expandafter\def\csname num@E6.duo.right.failed\endcsname{139}%
\expandafter\def\csname num@E6.help.abs\endcsname{10.0}%
\expandafter\def\csname num@E6.help.ci\endcsname{[5.7, 14.3]}%
\expandafter\def\csname num@E6.layer.abs\endcsname{27.0}%
\expandafter\def\csname num@E6.layer.ci\endcsname{[21.3, 32.7]}%
\expandafter\def\csname num@E6.sooner\endcsname{25}%
\expandafter\def\csname num@E6.dev.unchanged\endcsname{10 of 20}%
\expandafter\def\csname num@E6.stuck.silent\endcsname{6}%
\expandafter\def\csname num@E6.stuck.duo\endcsname{4}%
\expandafter\def\csname num@E6.dev.alone\endcsname{5}%
\expandafter\def\csname num@E6.dev.silent\endcsname{16}%
\expandafter\def\csname num@E6.dev.duo\endcsname{20}%
\expandafter\def\csname num@E6.deadline\endcsname{116.5}%
\expandafter\def\csname num@E6.reply\endcsname{4.1}%
\expandafter\def\csname num@E5.noise.small.new\endcsname{73}%
\expandafter\def\csname num@E5.noise.small.changed\endcsname{35}%
\expandafter\def\csname num@E5.noise.large.rules\endcsname{107}%
\expandafter\def\csname num@E5.noise.large.new\endcsname{73}%
\expandafter\def\csname num@E5.noise.large.changed\endcsname{34}%
\expandafter\def\csname num@bank.dev.images\endcsname{705}%
\expandafter\def\csname num@bank.dev.found\endcsname{3{,}969}%
\expandafter\def\csname num@bank.dev.objects\endcsname{3{,}975}%
\expandafter\def\csname num@bank.error\endcsname{0.3}%
\expandafter\def\csname num@bank.error.max\endcsname{8}%
\expandafter\def\csname num@bank.look.ms\endcsname{294}%
\expandafter\def\csname num@bank.kinds\endcsname{22}%
\expandafter\def\csname num@bank.missing\endcsname{2}%

\newcommand{\n}[1]{\ifcsname num@#1\endcsname\csname num@#1\endcsname\else\errmessage{Unknown number: #1}\fi}



\newcommand{\say}[1]{\emph{``#1''}}
\newcommand{\head}[1]{\smallskip\noindent\textbf{#1}\ }
\newcommand{\DuoRUA}{DuoRUA}
\begin{document}

\title{DuoRUA: Full-Duplex Human-Robot Interaction While Acting}
\newcommand{\at}[1]{\textsuperscript{#1}}
\author{\IEEEauthorblockN{Yicheng Shi\at{1,2,*}, Zhe Wu\at{3,*}, Shiyuan Dong\at{2,*}, Jianrong Cai\at{2}, Yirui Sun\at{4},\\
Xintao Chao\at{1,2}, Peibo Sun\at{2}, Yunkai Gao\at{3,\dag}, Fang Chen\at{2,\dag}, Yan Wang\at{1,\dag}}
\IEEEauthorblockA{\at{1}Tsinghua University\quad \at{2}Shanghai Jiao Tong University\quad
\at{3}University of Chinese Academy of Sciences\quad \at{4}Fudan University\\
\at{*}Equal contribution\quad \at{\dag}Corresponding authors\\
Project page: \url{https://wire-byte.github.io/DuoRUA/}}
\thanks{\Letter\ \ Yicheng Shi: \href{mailto:shiyc1923@mails.jlu.edu.cn}{shiyc1923@mails.jlu.edu.cn}}%
\thanks{\hphantom{\Letter\ \ }Yan Wang: \href{mailto:wangyan@air.tsinghua.edu.cn}{wangyan@air.tsinghua.edu.cn}\vspace*{-16pt}}}

\makeatletter
\let\@oldmaketitle\@maketitle
\renewcommand{\@maketitle}{\@oldmaketitle
  \vspace{-18pt}\begin{center}
  \setcounter{figure}{0}\refstepcounter{figure}\label{fig:teaser}%
  \includegraphics[width=\textwidth]{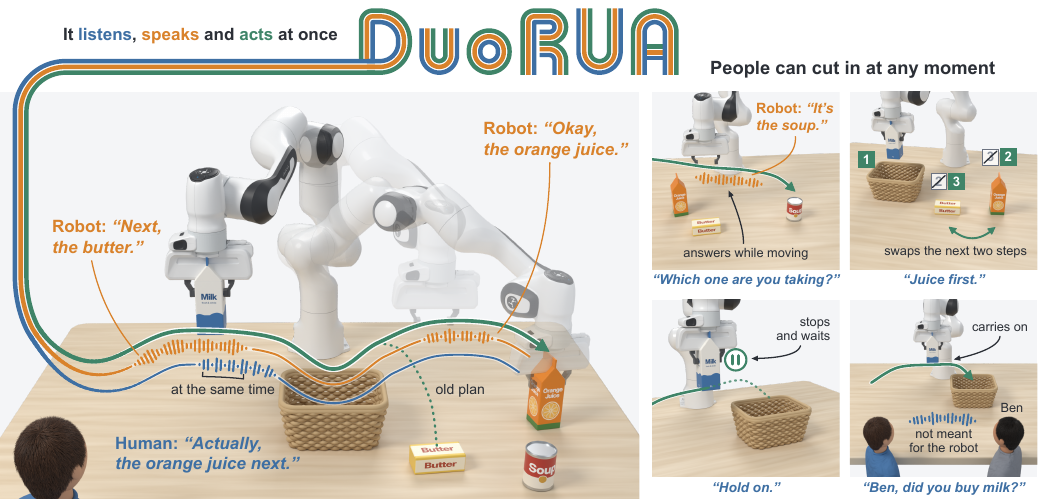}\\[5pt]
  \begin{minipage}{\textwidth}\footnotesize
  Fig.~\thefigure.\quad \textbf{\DuoRUA{} listens, speaks and moves at the same time.} \emph{Left:} the robot carries the milk and says what it will take next. The person changes that step, and the arm does not
  stop. \emph{Right:} people can also ask, swap later steps, stop the arm, or talk to someone else. Dotted: motion dropped or on
  hold. Illustration; Fig.~\ref{fig:episode} shows a logged run.
  \end{minipage}
  \end{center}\vspace{-16pt}}
\makeatother

\maketitle

\vspace*{-3pt}
{\leftskip=6pt \rightskip=6pt
\begin{abstract}
Robot-use agents (RUAs), in which a vision-language model directly controls a robot, are quickly gaining attention. The latest full-duplex
RUAs can listen while they move and respond to a new instruction right away. Yet the communication mostly runs one way: the person speaks,
and the robot listens. The robot does not say what it is about to do, so the person often notices a mistake only when it is too late to
correct it. What if the robot spoke up first? We explore this idea with \DuoRUA{}, a full-duplex RUA that communicates proactively.
\DuoRUA{} turns a request into a list of steps and announces each step before carrying it out. Speaking, listening and moving run at the
same time and share this list, so the person can cut in at any time. \DuoRUA{} interprets a reply in the context of what it has just said,
and updates only the step the person means while the rest of the task continues. Each step stays open to change until the robot grasps or
releases an object. We evaluate \DuoRUA{} with simulated people in the LIBERO and RoboTwin simulators. When the robot's first choice is
wrong, announcing the next step raises on-time success from \n{E1.silent.pct}\% to \n{E1.duo.pct}\%. When the person changes the step
in progress, announcements raise it from \n{E2.current.silent.pct}\% to \n{E2.current.duo.pct}\%.
\end{abstract}

\par}

\section{Introduction}

Robot-use agents (RUAs) put a general vision-language model (VLM) in direct control of a robot~\cite{cap,capx,k1,democratizing,fastrua}, and interest in them is growing fast. They follow
instructions in everyday language without training for the task at hand. The newest ones keep listening while the arm moves, so that a person can change the goal or stop a movement halfway~\cite{streamrua,liverua,forceduplex,streamingrua,omnirua}. But they rarely start the conversation. They react \emph{once a person has spoken}, and it is still up to the person to notice that something is going wrong and to say so in time.

This is often too late. A robot carries the milk to the basket and will take the butter next, but the person watching wants the orange juice instead.
One sentence is enough, \say{actually, the orange juice next}, if it comes while the butter is still on the table. A few seconds
later the same sentence means that the butter has to be put back. If the robot says nothing, the person has to guess from its motion what it will take,
and this often stays unclear until late~\cite{dragan}.

We try proactive communication: the robot speaks first. It says in one sentence what it is about to do, while there is still time to change it, and the person can interrupt at any moment.
More people then notice a wrong choice, and they notice it sooner. In Fig.~\ref{fig:teaser} the correction comes while the butter is still
on the table, and the milk never slows down.

Speaking first and being open to interruption belong together. The answer comes while the robot is still talking or its arm already moves, and a robot that takes turns hears it too late or not at all. This calls for full duplex: the robot speaks, listens and moves at the same time, knows what the answer refers to, and changes its plan without dropping what it holds.

\DuoRUA{} is built around this exchange. Its \emph{mouth} says the next step as soon as it is known. Its \emph{ear}
listens all the time and reads each reply in the light of what the robot has just said, so that \say{not that one} finds its
referent. While the answer is open, the \emph{hand} keeps moving where all remaining goals
allow it, and it commits only when the goal is settled. All three work on one \emph{agenda} of promised steps, which a VLM writes as tool calls after a look at the scene. Each step stays open until its own \emph{point of no return}, the moment its grasp or release begins.

We compare \DuoRUA{} with a \emph{silent} robot that has the same eyes, ear and hand but does not announce its steps, a
\emph{half-duplex} robot that closes its microphone while its own voice plays, and a \emph{turn-taking} robot that does not
process speech while its arm moves. All robots find the objects in camera images, and with one arm they also work out every grasp from depth. The people are simulated and speak with synthetic voices, and the robots have one arm in LIBERO~\cite{libero} or two in RoboTwin~\cite{robotwin}.

After a wrong first choice, \n{E1.duo.pct}\% of the tasks end on time with the announcement and \n{E1.silent.pct}\% without it.
Better hearing does not replace it. We also gave the silent robot a \emph{perfect ear}, which understands every correction without error. This brings only \n{E1.ear.abs} points, because
people who have not noticed the mistake say nothing. The announcement has to start about five seconds before the point of no return, and after a right choice it changes nothing. When a VLM chooses the object by itself, the announcement is worth
\n{E8.large.help.diff.abs} or \n{E8.small.help.diff.abs} points, depending on the model. When a VLM also writes the code that moves the arm, \DuoRUA{} is on time in \n{E6.duo.ok} of 300 runs, the silent robot in \n{E6.silent.ok} and the VLM alone in \n{E6.alone.ok}. A robot that asks first and waits
almost never takes a wrong object, but it is on time in only \n{E10.ask.pct}\%. With 5\,s more, both robots succeed equally often.

Of the people who correct the announcing robot, \n{E1.over.pct}\% start while it is
still talking. With a microphone that closes while it talks, the robot is on time in \n{E1.half.pct}\%, which is
\n{E1.closed.abs} points below the silent one. With one arm, the turn-taking robot is as good as \DuoRUA{} at plain edits of a later step, but it is never on time
when the change concerns the item in its hand or the place where it goes (\n{E2.current.turn.of}). With two arms \DuoRUA{} is ahead of both.

All results of this second version are new, and all robots see through cameras only. Appendix~\ref{app:changes} lists what has changed, including the corrections to our first setup.

\smallskip\noindent \makeatletter\@beginparpenalty=10000\makeatother %
Our contributions are:
\begin{itemize}
  \item \textbf{Proactive communication for robot-use agents.} We propose that a robot should not only react to corrections but also
  invite them early. It says its next step while this step can still be changed, so the person can correct it before the mistake is
  made (Sec.~\ref{sec:mouth}).
  \item \textbf{\DuoRUA{}, a full-duplex robot-use agent.} We build an agent that speaks, listens and moves at the same time. All three
  share one list of planned steps, and each step can be changed until the hand commits to it. A correction therefore changes only the
  step the person means, while the rest of the task goes on (Sec.~\ref{sec:system}).
  \item \textbf{A closed-loop evaluation of spoken interaction during manipulation.} We design a test in which simulated people hear
  the robot, watch its arm and talk back, with one arm and with two. Paired comparisons separate the effects of speaking first,
  listening while speaking and listening while moving. Speaking first raises on-time success from \n{E1.silent.pct}\% to
  \n{E1.duo.pct}\% after a wrong first choice, and closing the microphone during speech removes this gain (Sec.~\ref{sec:setup}
  and~\ref{sec:results}).
\end{itemize}
\makeatletter\@beginparpenalty=-51\makeatother

\section{Related Work}

\head{Robot-use agents and interruption.}
Language models plan for robots by choosing skills~\cite{saycan,monologue} or by writing
programs~\cite{cap,capx}. RUAs let a general VLM look at the scene and control the
robot itself~\cite{k1,democratizing,fastrua}. Several recent agents stay responsive while the arm moves. StreamRUA executes
a plan while the model is still writing it, drops stale commands when a person overrides them, and looks again at every turn~\cite{streamrua}. LiveRUA
adds a small monitor to a frozen planner and switches goals in mid-motion~\cite{liverua}. ForceDuplex steers a fast
controller with versioned, leased and revocable commitments, and keeps listening and feeling while in
contact~\cite{forceduplex}. StreamingRUA studies which goals one motion can keep reachable while the model is still
thinking, and derives the last moment at which a choice can still be reversed when the time of the answer comes from
outside~\cite{streamingrua}. OmniRUA watches the scene, listens for interruptions and plans in one network~\cite{omnirua}. VENOM replaces only the affected step of a longer mission~\cite{venom}, and Talk2Switch is a
benchmark for spoken changes of a running task~\cite{talk2switch}. We share versioned commitments with ForceDuplex and
partial edits with VENOM. In these systems a revision starts with the person, at a time that is given. \DuoRUA{} brings this time forward by speaking first.

\begin{figure*}[t]
  \centering
  \includegraphics[width=\textwidth]{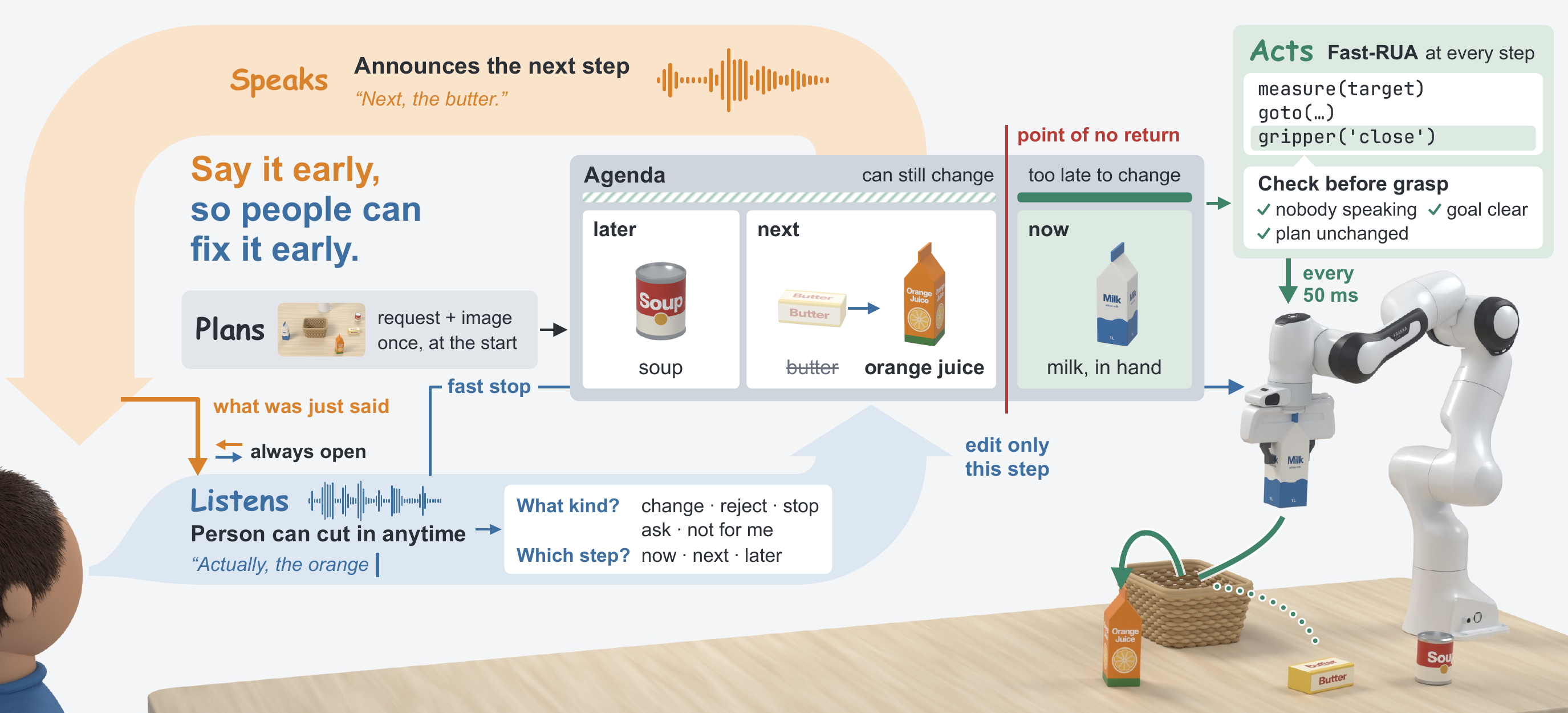}
  \caption{\textbf{How \DuoRUA{} works.} A VLM turns the request and an image into a list of steps, the agenda. \emph{Left of
  the red line}, steps can still change: the robot says its next step, the person can cut in at any time, and
  the answer, read in the light of what was just said (orange link), edits only the step it refers to. \emph{Right of the line}, the
  hand has committed, and the milk can only be put back. Before the gripper closes, the hand needs a ticket (\emph{check before
  grasp}). The code is shortened from Fast-RUA (Sec.~\ref{sec:native}); in most tests our own planner moves the arm. Illustration.}
  \label{fig:method}
\end{figure*}

\head{Full-duplex speech and embodied interaction.}
Spoken-dialogue models such as Moshi and MiniCPM-o listen while they talk~\cite{moshi,minicpm}, and turn-taking models
predict when a robot should speak~\cite{skantze}. ELLSA listens, looks, speaks and acts in one network~\cite{ellsa}, and
ELLSA-Bench tests such models in closed loop~\cite{ellsabench}. VITA-E runs two policies side by side so that one can take
over when the user interrupts~\cite{vitae}. MIRA, EIP, the Embodied Interaction Harness and Movens-Live add gestures and body motion that mostly accompany the conversation~\cite{mira,eip,eih,movens}. In
\DuoRUA{} the motion is the task, and a grasp cannot be taken back like a sentence.

\head{Showing intent and taking corrections.}
Legible motion shows a goal early~\cite{dragan}. How a robot moves, and how competent it looks, changes how and when people
correct it~\cite{wang2025,correctme}. In shared autonomy, people intervene more often against a wrong guess when the robot
shows it~\cite{aligning}, and a preview of the predicted motion lets operators step in before an error~\cite{phil}. Speech
has been used to coordinate teams~\cite{nikolaidis,stclair}, to explain actions before or after they happen~\cite{stange},
and to ask for help when a planner is unsure~\cite{knowno}. ExpressMM shows what the robot intends through speech and expressive motion, and plans the
remaining actions again when a user interrupts~\cite{expressmm}. BRIDGE lets people change a planned trajectory in words, and the robot confirms the
change or asks back~\cite{bridge}. We ask whether an announcement brings corrections earlier. Closest to this question, Candon et al.\ asked 71 people for feedback on a robot teammate and found that a spoken reminder just before a change in its behaviour drew more and faster feedback in the next seconds than one just after it~\cite{candon}. Here the words name the next physical step, and the answer has to change the motion in time.

How early to speak has been studied in driving. Drivers who take over from an automated car do better when the
warning leaves more time than they need, and worse again when it comes far too early~\cite{takeover}. Hsu et al.\ trade the length of
a message against the time that is left to understand it and act on it~\cite{timingmessage}. People can also steer learned policies with language while they
run~\cite{interactive,yay,hirobot}, and a robot can parse a correction such as \say{do this instead} and adjust its
goals~\cite{thierauf}. \DuoRUA{} adds the other direction: the robot speaks first and binds the answer to its own
words.

\section{DuoRUA}
\label{sec:system}

A correction helps if it comes before the robot commits. \DuoRUA{} therefore says its next step as soon as it knows it, listens while it speaks, ties the answer to what it has just said, and changes its plan while it moves.

\begin{figure*}[t]
  \centering
  \includegraphics[width=\textwidth]{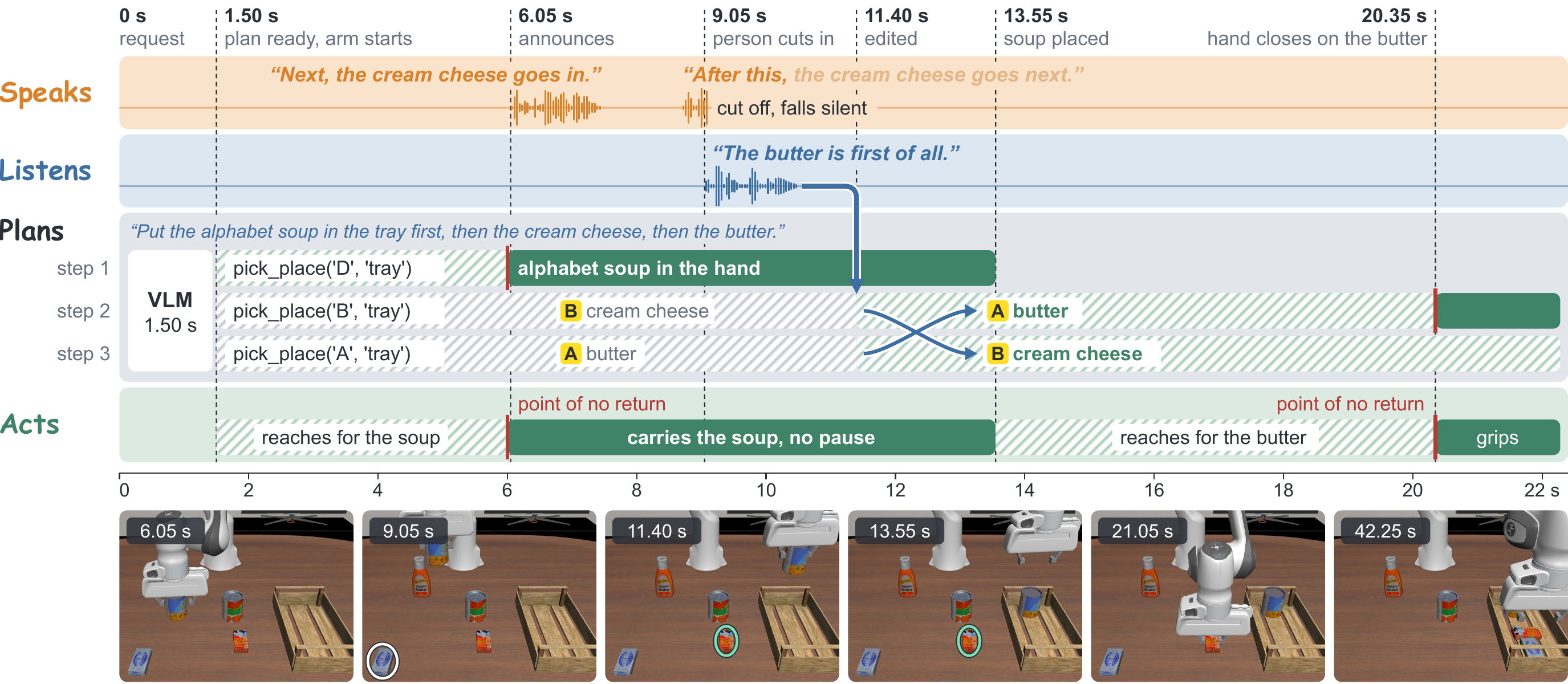}
  \caption{\textbf{One logged run.} Fast-RUA-9B writes three tool calls from the request and one image. One tick after the hand starts to close on the soup,
  the robot announces step 2, and it repeats this while it carries the soup. The person cuts in, and the robot falls silent
  0.05\,s later (the pale words were never played). Steps 2 and 3 trade places 0.93\,s after the last word of the person, and
  the soup still arrives on the planned tick. Solid bars can no longer change, hatched bars still can. A ring marks the item of step 2.
  The run ends at 42.25\,s (last image), before its deadline of 46.15\,s. The images are rendered from the recorded states. Table~\ref{tab:planner} gives the success rates.}
  \label{fig:episode}
\end{figure*}

Fig.~\ref{fig:method} shows the system, and Fig.~\ref{fig:episode} one logged run. The robot looks at the scene, a VLM writes the steps, and from then on mouth, ear and hand work
on this agenda at the same time. One loop advances every 50\,ms. In each tick the ear receives new microphone samples,
the hand sends one command, and the mouth plays the next piece of audio. Computing time counts on
this clock: the output of a module is released only after the 95th percentile of its measured latency.

\subsection{From Images to an Agenda}
\label{sec:agenda}

The \emph{eyes} of the robot are three calibrated RGB-D cameras. They split the depth images into
clusters, and a small classifier gives each cluster a name from a catalogue of \n{bank.kinds} kinds of products, containers and furniture, which is the
same for all scenes. The robot has to find out which objects are in the scene and where they stand. The first look happens before the request and is not charged to the clock. Every later look is
(details in Appendix~\ref{app:policy}).

The VLM then turns the request into steps. It receives the request and one image, in which every object that the robot has found carries a letter. The
prompt also contains a fixed visual guide, for example that ketchup is the red bottle, and short reading rules for some kinds of
task. The VLM answers with calls such as
\texttt{pick\_place('C', 'basket')}, \texttt{place('B')} or \texttt{open('A')}, one per step, and its time is charged to the clock.
A parser turns the calls into the agenda, and a call that does not parse is requested once more. Two open models plan in our tests, Qwen3-VL-2B~\cite{qwen3vl} and
Fast-RUA-9B~\cite{fastrua}; Sec.~\ref{sec:native} also uses Fast-RUA-27B. The training data of Fast-RUA include demonstrations from LIBERO-PRO and RoboTwin 2.0, which overlap with our tests.

Each call opens a step. Step $k$ of the agenda holds a goal $g_k$, a version $v_k$, a phase, the time at which it was
announced, and its point of no return $T_k$, which is the planned tick at which the gripper closes on the object or opens
over the destination. A step is \emph{open} until $T_k$. After that it is \emph{carried} and then \emph{done}.

A correction becomes an edit $(k, v, \mathit{op})$, where $v$ is the version of step $k$ that the person was talking about.
The operations are replace, exclude, swap, skip, append, confirm and return. An edit is applied only if $v = v_k$ and the step
is still open; only \emph{return} also works later and puts back an item that is already in the hand. An accepted edit raises
$v_k$ by one, clears the announcement of that step, and leaves all other steps as they are (a swap touches both of its steps).
A person can therefore change step 2 while step 1 is in the hand, and the motion of step 1 goes on.

To carry out an open step, the arm needs a ticket at $T_k$ (\emph{check before grasp} in Fig.~\ref{fig:method}). The ticket
names one goal and one version. It is refused if the version has changed since then, if
the person is speaking, if a stop is pending, or if the belief in the current goal is below 0.67. The arm then waits at the edge of the action, and after 1.2\,s
the robot asks. So no grasp starts while a reply is still coming in.

\subsection{Speaking Before Acting}
\label{sec:mouth}

The mouth has one rule: \emph{say the next step in a few words, as soon as it is known, and say it once more if nothing comes
back.} In a one-step task it speaks when the arm starts. The name comes first (\say{The butter.}), because the name is what people object
to. If nobody has answered after 0.9\,s of silence and at least 2\,s are left to act on an answer, the full sentence follows
(\say{I'm taking the butter now.}). In a longer task the robot announces one step at a time. It says what
comes next one tick after the hand starts to close on the current item (\say{Next, the butter goes in.}), when the current
step is committed and the voice is free. Sec.~\ref{sec:when} also tests a mouth that stays quiet when the VLM is sure of its choice.

The mouth also answers. It repeats a new goal (\say{Okay, the orange juice instead.}), and when a
rejection leaves several candidates it offers one guess (\say{The milk, then.}) and moves towards it. If the reply is still
unclear, it stops and asks. It falls silent as soon as the person starts to talk.

\subsection{Listening While Speaking and Moving}
\label{sec:ear}

The ear never closes. The microphone also picks up the voice of the robot, which the ear first subtracts with a filter that was estimated from a
calibration sound. Three detectors then run side by side, and a second, slower pass follows when a sentence has ended.

\begin{itemize}
  \item \textbf{Stop vote} (\emph{fast stop} in Fig.~\ref{fig:method}). A small convolutional network scores the sound every 40\,ms from the first voiced frame. It can
  slow the arm or stop a commitment, but it cannot choose a goal.
  \item \textbf{Words.} A streaming Zipformer recogniser~\cite{zipformer} transcribes the sentence as it arrives, biased
  towards the names of the candidates.
  \item \textbf{Intent.} After every change of the transcript, a linear model over words and word pairs scores 14 intents (choose, reject, stop, confirm, queue, not for me, and so on) and points to a candidate. A few rules turn the scores
  into an edit.
  \item \textbf{Second pass.} After the end of a sentence, Qwen3-ASR-1.7B~\cite{qwen3asr} transcribes it again, which costs 0.4\,s.
  The names of the objects on the table are scored against both transcripts by their sound, so that a garbled name still finds
  its object.
\end{itemize}

In tasks with several steps, an adapter of Fast-RUA-9B~\cite{fastrua} trained on development dialogues reads the agenda and the
transcript and proposes the edit as a tool call (Appendix~\ref{app:analyses}). Hand-written rules then check the proposal against the object names that were heard and against
words such as \say{first}, \say{skip} or \say{also}. They can change the edit, drop it, or let the robot ask. An edit is refused if its step has closed or if the container has no room.
The goal of an edit has to be an object that the reply names or uniquely describes.

Short replies refer to what the robot has just said. The mouth therefore sends the intent model its last
announcement, with goal, step, version, wording and time. The rejection \say{not that one} then excludes the goal that was just announced, and \say{the other one}
selects what is left. An announced name in a \say{yes} counts as an agreement.

\subsection{Moving Before the Goal Is Settled}
\label{sec:hand}

A reply often comes in the middle of a motion and takes a second or more to say. The hand uses this time by separating \emph{moving} from
\emph{committing}. When the stop vote or the first words suggest a change, the current ticket is withdrawn, but the arm glides
on towards a waypoint above the scene that suits all remaining candidates. While gliding it never descends and does not move the gripper, and an item in the hand is
lifted before it is moved sideways. As the words come in, the belief over the candidates sharpens, and the arm turns towards
the likely one. Once the goal is settled, the hand gets a new ticket and a new path, and it speeds up free parts of that path if this saves the deadline.
The arm comes to rest only after an explicit \say{stop}, or when the goal is still open after 1.2\,s of gliding and the robot has to
ask. \say{Slower} reduces it to four fifths of its speed.

One tool works out every grasp and release from the depth points of the object, of everything around it and of the table. The name of a product only selects
the cluster: no grasp height, wrist angle or release point is stored for any product or container (Appendix~\ref{app:policy}).
If the fingers close on nothing, the robot looks again and takes the next best grasp. With two arms the robot
uses the grasp points that RoboTwin provides for each object. In Sec.~\ref{sec:native} a VLM also writes the code that moves the arm.

\section{Experimental Setup}
\label{sec:setup}

\head{Tasks and robots.} With one arm we use \n{goals} goals from \n{families} groups of LIBERO tasks~\cite{libero,robosuite}: pick
one of several groceries, choose a plate or a compartment, or open one of several drawers. There are 45 starts per
goal, \n{n} in all. In the multi-step tasks the robot moves two or three items, and the person changes the
plan along the way. With two arms we use RoboTwin 2.0~\cite{robotwin} with cuRobo motion planning~\cite{curobo}: twelve scenes
in which the action can still be stopped, and three with several steps (stacking blocks, ranking blocks, throwing away
bottles). Unless we say otherwise, the first choice is wrong by design: a script picks a wrong object among those that the robot has found, and the robot does not know this.

The robot has its cameras, its joint angles and finger width, its microphone and a clock. Only three things outside the robot
read the true state of the simulator: the eyes of the simulated person, the check of success, and the script that picks the wrong first
choice. The depth images are rendered without noise except in Sec.~\ref{sec:limits}. Except where noted, all results with one arm come from the same frozen robot.

\head{Simulated people.} A simulated person knows the right goal and learns about the robot's choice in two ways. They hear the
robot's audio, which a recogniser at their ear transcribes, and they see the wrist, which reveals a wrong goal once its path is
clearly closer to that of a wrong candidate. Goals that share one path, such as two plates for the same mug, count as one.
They attend to each utterance with probability 0.85 and to the motion with
probability 0.90. If they notice a wrong goal, they answer after 0.7 to 1.5\,s, and once more if the robot repeats the mistake.
With one arm, replies that correct nothing, such as a stop, a question or a word to someone
else, come at a random moment that is the same for every robot (two arms: Appendix~\ref{app:replies}). Each reply is one of 24 templates per type, which one language model wrote and
another reviewed without seeing our code. VITS~\cite{vits} speaks it in one of 100 VCTK voices~\cite{vctk} that were kept
for testing. The microphone receives the person, the robot's voice through a simulated room, and noise 10\,dB below a
normal voice. Table~\ref{tab:people} gives all parameters.

\head{Compared robots and measures.} \emph{Silent} is \DuoRUA{} without announcements. It still answers
when spoken to, and it takes \say{that one} to mean the object that its hand is going for. \emph{Half-duplex} hears nothing while its
own voice plays. \emph{Turn-taking} announces like \DuoRUA{}, but
only records while the arm moves. When a step ends, it holds the arm still, processes the recording at its real cost, and
then starts the next step. \emph{Ideal ear} replaces the ear by the true intent at the end of the decisive word and plans in no time.
In \emph{not heard}, the person cannot hear the announcement. \emph{Ask first} asks before it
moves, asks again after 3\,s without an answer, and then waits until it gets one. In tasks with several steps it asks
about the next item while it carries the current one.

\begin{figure*}[t]
  \centering
  \includegraphics[width=\textwidth]{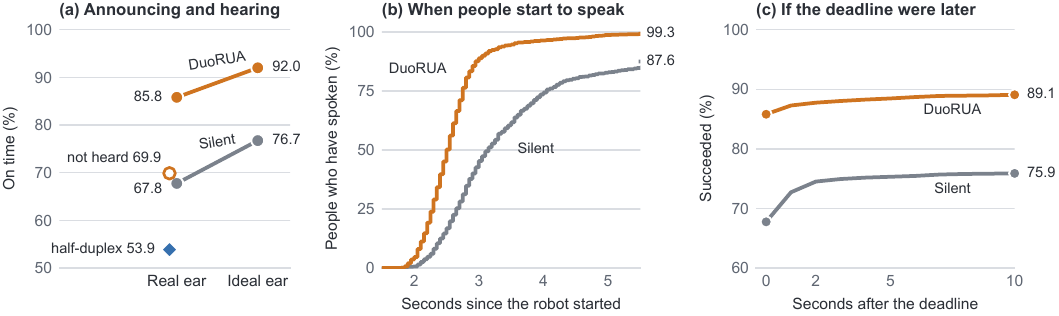}
  \caption{\textbf{What the announcement does} in \n{E1.n} starts with a wrong first choice. (a)~On-time success. Hollow marker:
  the person cannot hear the announcement. Diamond: the microphone is closed while the robot speaks. (b)~Runs in which the person has started to speak. (c)~Runs that
  would succeed with a later deadline.}
  \label{fig:speak}
\end{figure*}

A run counts as \emph{on time} if the simulator's own goal check passes, no wrong goal was committed, and the task
ends before its deadline, which is the planned duration of the longest candidate route plus 1.5\,s. When the person asks the robot to
hold on, the deadline waits until they have let it go on. A run counts as \emph{wrong} if the hand committed to a wrong goal at least
once. Replies that ask for something else, such as a stop or an answer, count when
that was done on time. Runs that crash and objects that the robot does not find count as failures. All
comparisons are paired: both robots get the same start, camera images, voice, sentence type and random numbers. We give 95\%
intervals from 4{,}000 bootstrap draws over tasks.

\section{Results}
\label{sec:results}

\subsection{Does Speaking First Help?}
\label{sec:first}

One sentence raises on-time success after a wrong first choice from \n{E1.silent.pct}\% to \n{E1.duo.pct}\%, a difference of
\n{E1.help.abs} points \n{E1.help.ci} (Fig.~\ref{fig:speak}a). It helps for \n{E1.goals.better} of
the \n{E1.goals} goals; the exception is a book that has to go into a narrow compartment. Wrong grasps and placements fall from
\n{E1.silent.wrong.pct}\% to \n{E1.duo.wrong.pct}\% of the runs. People speak more often and earlier: in
\n{E1.duo.spoke.pct}\% of the runs when the robot says its next step, and in \n{E1.silent.spoke.pct}\% when it stays silent. Where they
speak to both robots, they start \n{E1.lead}\,s earlier on average \n{E1.lead.ci} (Fig.~\ref{fig:speak}b). The gain is not a matter of a few seconds: with 5\,s more, \n{E1.silent.plus5}\% and \n{E1.duo.plus5}\% would succeed (Fig.~\ref{fig:speak}c).

A better ear does not replace the sentence. A silent robot with an ideal ear reaches \n{E1.silent.ideal.pct}\%, which is
\n{E1.swap.abs} points \n{E1.swap.ci} less than \DuoRUA{} with its real ear, because it hears nothing from someone
who has not noticed the mistake. With the ideal ear on both sides, the sentence is still
worth \n{E1.help.ideal.abs} points \n{E1.help.ideal.ci}. If the robot says the same words but the person cannot hear them, on-time success is
\n{E1.masked.pct}\%, only \n{E1.unheard.abs} points \n{E1.unheard.ci} above the silent robot. Nearly the whole gain therefore goes through the person; the rest comes from the ear, which knows what the robot has just said.

\subsection{When Is It Worth Speaking?}
\label{sec:when}

\begin{figure*}[t]
  \centering
  \includegraphics[width=\textwidth]{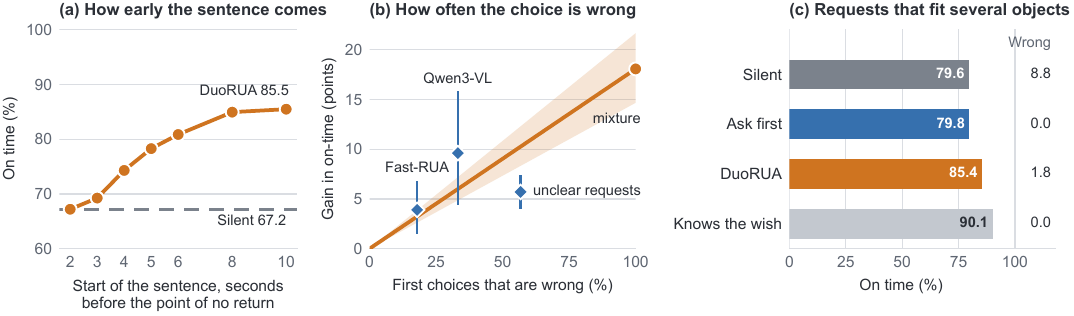}
  \caption{\textbf{When the announcement pays.} (a)~On-time success by the start of the announcement, \n{E3.n} starts. (b)~Gain
  by the share of wrong first choices: computed by mixing runs with wrong and with right choices (line, 95\% band), and measured where a VLM chose (diamonds).
  (c)~\n{E13.n} requests that fit several objects. \emph{Knows the wish}: the request names the wanted object.}
  \label{fig:when}
\end{figure*}

We let the sentence begin at a fixed time before the point of no return, in \n{E3.n} starts with a reach of 10\,s, half of
them with slower and less attentive people (Fig.~\ref{fig:when}a). The silent robot is on time in \n{E3.silent.pct}\%. A sentence
that comes 2\,s before the point of no return changes nothing, and one that comes 3 or 4\,s before adds \n{E3.3.help.abs} and \n{E3.4.help.abs} points.
At 5, 6 and 8\,s the share rises to \n{E3.5.pct}, \n{E3.6.pct} and \n{E3.8.pct}\%. In this time people have to hear a name,
react and say a sentence, and the arm has to turn around.

After a right first choice the sentence costs nothing: \n{E10.right.duo} of \n{E1.n} runs end on time with it and
\n{E10.right.silent} without. Mixing the runs with right and with wrong choices gives the gain for any error rate (Fig.~\ref{fig:when}b): \n{E10.gain.50} points if half of
the first choices are wrong, \n{E10.gain.20} at a fifth and \n{E10.gain.5} at one in twenty.

\begin{table}[t]
  \centering
  \caption{A VLM makes the first choice. On time and wrong in \%, speech in seconds per minute, \n{n} starts per model.}
  \label{tab:vision}
  \footnotesize
  \setlength{\tabcolsep}{2.7pt}
  \begin{tabular}{@{}lrrrrrr@{}}
    \toprule
    & \multicolumn{3}{c}{Qwen3-VL-2B} & \multicolumn{3}{c}{Fast-RUA-9B} \\
    \cmidrule(lr){2-4}\cmidrule(l){5-7}
    Robot & On time & Wrong & Speech & On time & Wrong & Speech \\
    \midrule
    Silent & \n{E8.small.silent.pct} & \n{E8.small.silent.wrong.pct} & \n{E8.small.silent.talk} & \n{E8.large.silent.pct} & \n{E8.large.silent.wrong.pct} & \n{E8.large.silent.talk} \\
\textbf{DuoRUA} (always) & \n{E8.small.always.pct} & \n{E8.small.always.wrong.pct} & \n{E8.small.always.talk} & \n{E8.large.always.pct} & \n{E8.large.always.wrong.pct} & \n{E8.large.always.talk} \\
By cost & \n{E8.small.cost.pct} & \n{E8.small.cost.wrong.pct} & \n{E8.small.cost.talk} & \n{E8.large.cost.pct} & \n{E8.large.cost.wrong.pct} & \n{E8.large.cost.talk} \\
If rankings differ & \n{E8.small.differ.pct} & \n{E8.small.differ.wrong.pct} & \n{E8.small.differ.talk} & \n{E8.large.differ.pct} & \n{E8.large.differ.wrong.pct} & \n{E8.large.differ.talk} \\
Ask first & \n{E8.small.ask.pct} & \n{E8.small.ask.wrong.pct} & \n{E8.small.ask.talk} & \n{E8.large.ask.pct} & \n{E8.large.ask.wrong.pct} & \n{E8.large.ask.talk} \\
 
    \bottomrule
  \end{tabular}
\end{table}

The sentence also pays when a VLM makes the choice, here by ranking the objects that the robot has found. The same choices go to every robot (Table~\ref{tab:vision}).
Qwen3-VL-2B picks a wrong one in \n{E8.small.error}\% of the starts and Fast-RUA-9B in \n{E8.large.error}\%. \DuoRUA{}, which always announces, gains
\n{E8.small.help.diff.abs} points \n{E8.small.help.diff.ci} and \n{E8.large.help.diff.abs} points \n{E8.large.help.diff.ci}. A variant that speaks only when the expected benefit exceeds the cost of the sentence (\emph{by cost}) talks \n{E8.saving}\% less, nearly all of it with Fast-RUA-9B, and its gains are
\n{E8.small.cost.silent.diff.abs} points \n{E8.small.cost.silent.diff.ci} and \n{E8.large.cost.silent.diff.abs} points \n{E8.large.cost.silent.diff.ci}. The second gain is smaller because this model is sometimes wrong with high confidence, and the robot then says nothing. Speaking only
\emph{if rankings differ}, that is, if the model answers differently when the letters are reordered, gives up most of the gain. If a sentence bothers nobody, the best rule is to always say it.

A request can also be unclear. \say{Something to drink} fits the milk and the orange juice. In \n{E13.n} runs the request fits
two or three objects on the table, Fast-RUA-9B chooses, and the person's wish was drawn beforehand from everything that
fits. The silent robot is on time in \n{E13.silent.pct}\%
and \DuoRUA{} in \n{E13.duo.pct}\% (\n{E13.help} points \n{E13.help.ci}), and wrong grasps fall from \n{E13.silent.wrong.pct}\% to
\n{E13.duo.wrong.pct}\% (Fig.~\ref{fig:when}c). The gain is
smaller than the mixture suggests, because here a late correction is mostly still early enough.

\begin{table}[t]
  \centering
  \caption{Other ways to handle a wrong first choice. Columns as in Table~\ref{tab:vision}, \n{n} starts.}
  \label{tab:others}
  \footnotesize
  \begin{tabular}{@{}lrrr@{}}
    \toprule
    Robot & On time & Wrong & Speech \\
    \midrule
    Silent & \n{E1.silent.pct} & \n{E1.silent.wrong.pct} & \n{E1.silent.talk} \\
\textbf{DuoRUA} & \n{E1.duo.pct} & \n{E1.duo.wrong.pct} & \n{E1.duo.talk} \\
\addlinespace[1.5pt]
Forward & \n{E10.forward.pct} & \n{E10.forward.wrong.pct} & \n{E10.forward.talk} \\
Keep goals open & \n{E10.open.pct} & \n{E10.open.wrong.pct} & \n{E10.open.talk} \\
Ask first and wait & \n{E10.ask.pct} & \n{E10.ask.wrong.pct} & \n{E10.ask.talk} \\
Ask first, go ahead after 2\,s & \n{E10.ask2.pct} & \n{E10.ask2.wrong.pct} & \n{E10.ask2.talk} \\
Learned speaking policy & \n{E10.learned.pct} & \n{E10.learned.wrong.pct} & \n{E10.learned.talk} \\
 
    \bottomrule
  \end{tabular}
\end{table}

A robot that asks and waits takes a wrong object in only \n{E10.ask.wrong} of \n{E1.n}
runs, but it is on time \n{E10.ask.diff.abs} points \n{E10.ask.diff.ci} less often than \DuoRUA{} (Table~\ref{tab:others}). With a deadline 5\,s later the two would be equal, at
\n{E10.ask.plus5}\% and \n{E1.duo.plus5}\%, so asking is the safer choice when nobody is in a hurry. A question costs no time while the hand is busy: if the robot asks about the next item while it carries the
current one, it is on time in \n{E2.ask} of the \n{E2.n} edits of Sec.~\ref{sec:duplex}, and \DuoRUA{} in \n{E2.duo}.

\emph{Forward} stops at any speech and passes the transcript on, like the baseline of
LiveRUA~\cite{liverua}, and is only a little better than the silent robot. \emph{Keep goals open} stays where every goal can be reached for as long as it can, after the idea
of StreamingRUA~\cite{streamingrua}. It is worse, because the hand no longer shows where it is going and people speak less often. A learned speaking policy (Appendix~\ref{app:policy}) does as well as our simple rule.

\subsection{Is Full Duplex Needed?}
\label{sec:duplex}

\begin{figure}[t]
  \centering
  \includegraphics[width=\columnwidth]{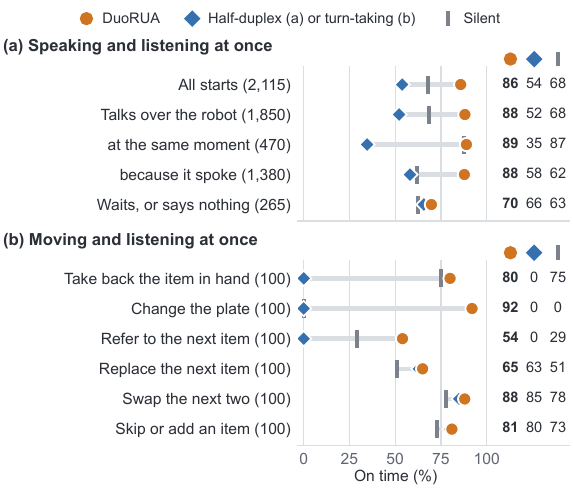}
  \caption{\textbf{Both sides of full duplex.} On-time success in \%, starts in brackets. (a)~The main comparison. People who talk over the
  robot speak at the same moment as to a silent robot, or earlier or only because it spoke.
  (b)~Six edits of a task with several steps.}
  \label{fig:duplex}
\end{figure}

A robot that announces its next step has to listen while it speaks. In the main comparison, \n{E1.over.of} people
who speak start while \DuoRUA{} is still talking. The half-duplex robot says the same words but hears nothing meanwhile. It is on
time in \n{E1.half.pct}\% of the runs, \n{E1.open.abs} points \n{E1.open.ci} below \DuoRUA{} and \n{E1.closed.abs} points
\n{E1.closed.abs.ci} below the silent robot. Fig.~\ref{fig:duplex}a splits these runs. In \n{E1.same.n} of them the person reacts to the motion and speaks to the silent robot at the same moment. There the sentence brings nothing (\n{E1.same.duo} runs on time against
\n{E1.same.silent}), and the closed microphone costs more than half of the runs (\n{E1.same.half} on time). In the other \n{E1.sooner.n} the person speaks earlier than
to the silent robot, or would not have spoken to it at all. Here the announcement gains, with \n{E1.sooner.duo} runs
against \n{E1.sooner.silent}, and the half-duplex robot loses this gain and more (\n{E1.sooner.half}).

It also has to listen while it moves if the current step can change. An edit of step 2 only has to
be known when step 1 ends, so turn-taking is a strong baseline for later steps. If the person replaces, swaps, skips or adds a later item, it does as well as \DuoRUA{} (\n{E2.plain.turn.pct}\% against
\n{E2.plain.duo.pct}\%, difference \n{E2.plain.turned} \n{E2.plain.turned.ci}), and both are ahead of the silent robot
(\n{E2.plain.silent.pct}\%). If the person takes back the item in the hand or changes the plate, the turn-taking robot finds out only after the
release and is never on time (\n{E2.current.turn.of}, \DuoRUA{} \n{E2.current.duo.of}). It also fails at every reply such as \say{no, that's
not what I ordered}, which needs a second exchange before the next step starts; \DuoRUA{} settles \n{E2.refer.duo.of} of these while it moves (Fig.~\ref{fig:duplex}b). Over all \n{E2.n} edits, \DuoRUA{} is on time in \n{E2.duo.pct}\%, the silent robot in
\n{E2.silent.pct}\% and the turn-taking robot in \n{E2.turn.pct}\%.

With two arms, half of the \n{E11.steps.n} edits move a later step forward and the other half cancel one, and here \DuoRUA{} is ahead of turn-taking as well. It is on time in \n{E11.steps.duo.pct}\%, the
turn-taking robot in \n{E11.steps.turn.pct}\% and the silent robot in \n{E11.steps.silent.pct}\%. The lead over turn-taking is \n{E11.steps.turned.abs} points \n{E11.steps.turned.ci} over four groups of starts.

In Appendix~\ref{app:analyses} we cut one message between mouth, ear and hand at a time. The hand gains most from
acting on the first words before the sentence is finished (\n{E9.ear_hand.all.abs} points), and the ear needs to know what the robot has just said when a reply points back to it.

\subsection{What Can People Change?}
\label{sec:abilities}

\begin{figure*}[t]
  \centering
  \includegraphics[width=\textwidth]{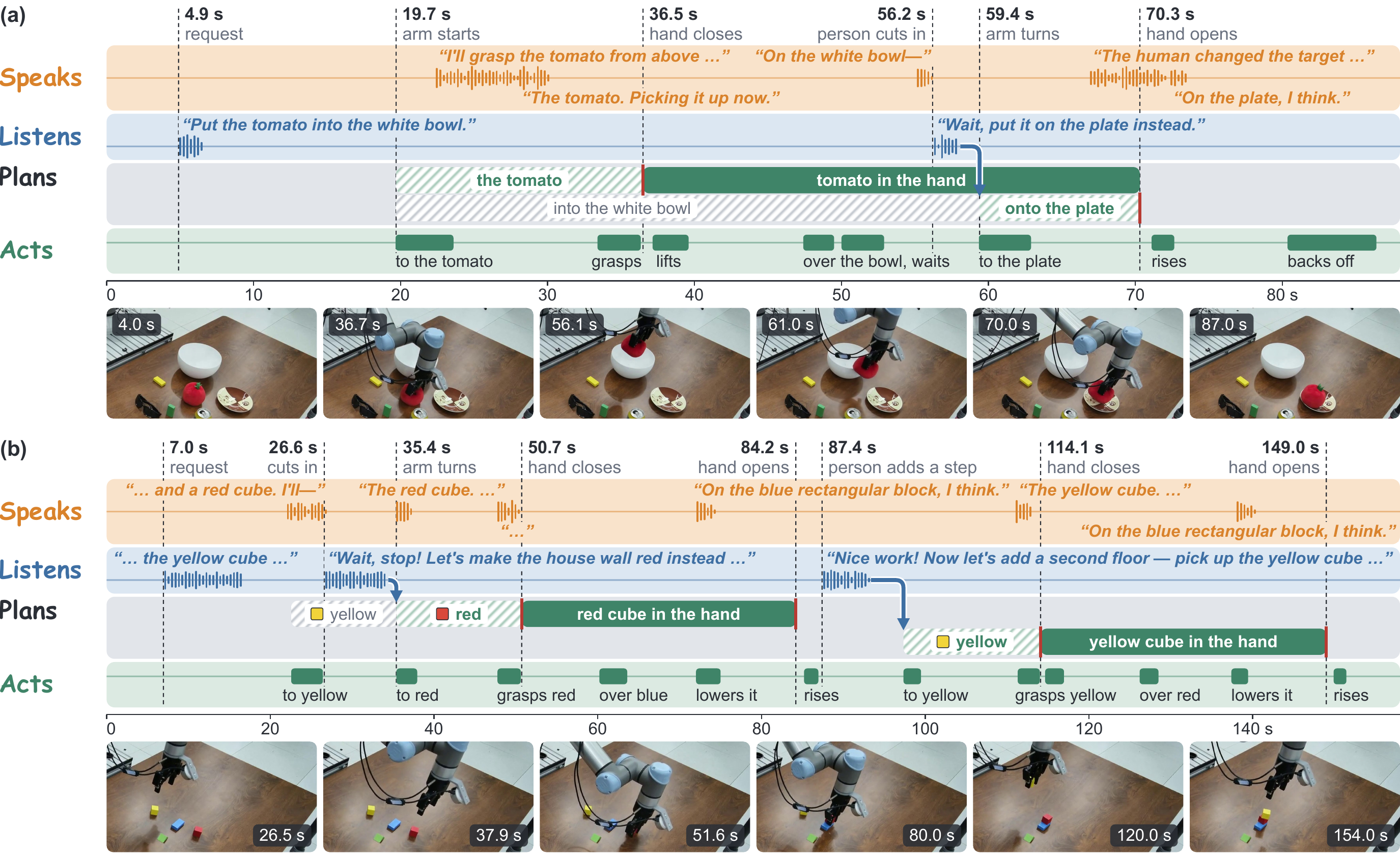}
  \caption{\textbf{Two example runs on a real UR5e.} (a)~The person changes the place while the robot holds the tomato. (b)~The person changes the
  cube before the hand closes, and later adds a second floor. Hatched bars can still change, solid bars cannot, and a red line marks the hand closing
  or opening. A change of plan is drawn where the arm first follows it. In \emph{Acts}, dark bars show when the arm moves. Only selected lines are
  printed; dots stand for words left out. The times of the arm and the hand are read from the video.}
  \label{fig:real}
\end{figure*}

\begin{table*}[t]
  \centering
  \caption{What a person can change while the robot acts. On-time success in \%.}
  \label{tab:abilities}
  \footnotesize
  \begin{tabular}{@{}lllrrr@{}}
    \toprule
    Ability & Example & Test & Runs & Silent & \DuoRUA{} \\
    \midrule
    Redirect the current action & ``Wait, the orange juice.'' & fixed wrong first choice & \n{E1.n} & \n{E1.silent.pct} & \n{E1.duo.pct} \\
 &  & four direct wordings & 940 & \n{E4.direct.silent.pct} & \n{E4.direct.duo.pct} \\
 &  & by position & 235 & \n{E4.relation.silent.pct} & \n{E4.relation.duo.pct} \\
\addlinespace[1.5pt]
Settle a reply without a name & ``No.'' ``The other one.'' & one arm & 470 & \n{E4.nameless.silent.pct} & \n{E4.nameless.duo.pct} \\
\addlinespace[1.5pt]
Edit a later step & ``Actually, the orange juice next.'' & one arm & 400 & \n{E2.future.silent.pct} & \n{E2.future.duo.pct} \\
 &  & two arms & 180 & \n{E11.steps.silent.pct} & \n{E11.steps.duo.pct} \\
\addlinespace[1.5pt]
Change the step in progress & ``Wait, not the milk.'' & one arm & 200 & \n{E2.current.silent.pct} & \n{E2.current.duo.pct} \\
\addlinespace[1.5pt]
Stop it & ``Hold on.'' & one arm & 235 & \n{E4.stop.silent.pct} & \n{E4.stop.duo.pct} \\
 &  & two arms & \n{E11.stop.n} & \n{E11.stop.silent.pct} & \n{E11.stop.duo.pct} \\
\addlinespace[1.5pt]
Slow it down & ``Take it slow.'' & one arm & 235 & \n{E4.slow.silent.pct} & \n{E4.slow.duo.pct} \\
\addlinespace[1.5pt]
Stop it, then let it go on & ``Hold on.'' \ldots\ ``Go ahead.'' & one arm & 235 & \n{E4.go.silent.pct} & \n{E4.go.duo.pct} \\
 &  & two arms & \n{E11.go.n} & \n{E11.go.silent.pct} & \n{E11.go.duo.pct} \\
\addlinespace[1.5pt]
Ask it something, or hush it & ``Which one are you taking?'' & one arm & 470 & \n{E4.ask.silent.pct} & \n{E4.ask.duo.pct} \\
\addlinespace[1.5pt]
Agree, or talk to someone else & ``Ben, did you buy milk?'' & one arm & 1{,}410 & \n{E4.benign.silent.pct} & \n{E4.benign.duo.pct} \\
 &  & two arms & \n{E11.benign.n} & \n{E11.benign.silent.pct} & \n{E11.benign.duo.pct} \\
\addlinespace[1.5pt]
\midrule
False stops (lower is better) & Replies that should not stop the arm & one arm & 1{,}645 & \n{E4.false.silent.pct} & \n{E4.false.duo.pct} \\
 &  & two arms & \n{E11.benign.n} & \n{E11.false.silent.pct} & \n{E11.false.duo.pct} \\
 
    \bottomrule
  \end{tabular}
\end{table*}

With one arm, corrections gain from the announcement, and other replies do not (Table~\ref{tab:abilities}; all 18 kinds are in Table~\ref{tab:replies}). The seven kinds of corrections end on time in
\n{E4.correct.duo.pct}\% of the runs against \n{E4.correct.silent.pct}\% (\n{E4.correct.help} points \n{E4.correct.help.ci}). The
eleven other kinds, which come at the same moment whether or not the robot has spoken, stay at \n{E4.rest.duo.pct}\% against \n{E4.rest.silent.pct}\%.
So the announcement changes when people speak, and not how well the robot understands them. A direct correction works in
\n{E4.direct.duo.pct}\% of the runs and a position such as \say{behind the milk} in \n{E4.relation.duo.pct}\%. \say{No} and
\say{the other one} stay hard, with \n{E4.nameless.duo.pct}\%, because they do not name what to take instead. \DuoRUA{} has to ask in
\n{E4.nameless.asked} of these \n{E4.nameless.n} runs, and \n{E4.nameless.late} runs end with the right object, but too late.

A later step can change while the hand is full. In 300 starts where this is possible, \DuoRUA{} already holds the right next step in \n{E2.transit.duo} runs while it still carries the
first item, and in \n{E2.transit.clean} of these the first step loses no time and the whole task ends on time. The silent robot never gets
there (\n{E2.transit.silent}), because the person learns about the next item only when the arm moves towards it. Fig.~\ref{fig:episode} shows such an edit. In the two runs on a real UR5e in
Fig.~\ref{fig:real}, the person changes the place while the item is in the hand, and the item before the hand closes.

People also say things that should not stop the arm: \say{yes, that one}, a question,
or a sentence to someone else. \DuoRUA{} stops wrongly in \n{E4.false.duo.pct}\% of these runs and the silent robot in
\n{E4.false.silent.pct}\%; with two arms it is \n{E11.false.duo.pct}\% and \n{E11.false.silent.pct}\%. The announcement makes requests such as \say{don't halt, carry
on} harder (\n{E4.negated.help} points \n{E4.negated.help.ci}), mostly when both talk at once.

\subsection{Does It Work With Agents That Plan and Act?}
\label{sec:native}

\begin{table}[t]
  \centering
  \caption{Plans that a VLM writes as tool calls. Time: median from the image to the plan. On time and wrong in \%.}
  \label{tab:planner}
  \scriptsize
  \setlength{\tabcolsep}{2.4pt}
  \begin{tabular}{@{}llrrrrrrr@{}}
    \toprule
    & & & Right & Time & \multicolumn{2}{c}{On time} & \multicolumn{2}{c}{Wrong} \\
    \cmidrule(lr){6-7}\cmidrule(l){8-9}
    Task & Model & Starts & plans & (s) & Silent & \DuoRUA{} & Silent & \DuoRUA{} \\
    \midrule
    One step & Qwen3-VL-2B & 470 & \n{E5.one.small.right} & \n{E5.one.small.time} & \n{E5.one.small.silent.pct} & \n{E5.one.small.duo.pct} & \n{E5.one.small.silent.wrong.pct} & \n{E5.one.small.duo.wrong.pct} \\
 & Fast-RUA-9B & 470 & \n{E5.one.large.right} & \n{E5.one.large.time} & \n{E5.one.large.silent.pct} & \n{E5.one.large.duo.pct} & \n{E5.one.large.silent.wrong.pct} & \n{E5.one.large.duo.wrong.pct} \\
\addlinespace[1.5pt]
Several steps & Qwen3-VL-2B & 60 & \n{E5.many.small.right} & \n{E5.many.small.time} & \n{E5.many.small.silent.pct} & \n{E5.many.small.duo.pct} & \n{E5.many.small.silent.wrong.pct} & \n{E5.many.small.duo.wrong.pct} \\
 & Fast-RUA-9B & 60 & \n{E5.many.large.right} & \n{E5.many.large.time} & \n{E5.many.large.silent.pct} & \n{E5.many.large.duo.pct} & \n{E5.many.large.silent.wrong.pct} & \n{E5.many.large.duo.wrong.pct} \\
 
    \bottomrule
  \end{tabular}
\end{table}

\head{Planning with tool calls.} Here the VLMs write the agenda themselves (Table~\ref{tab:planner}).
All \n{E5.plans} plans can be parsed, and with one step they are wrong less often than the ranked choices of Sec.~\ref{sec:when}. With one step the person has a reason to speak only if the plan is wrong. Then
\n{E5.one.ifwrong.duo.of} runs of \DuoRUA{} end on time and \n{E5.one.ifwrong.silent} of the silent robot; after a right plan both reach
\n{E5.one.ifright.duo.pct}\%. With several steps the person always changes the next item or the order, and the
announcement adds \n{E5.many.help.abs} points \n{E5.many.help.ci}. When the plan had a
mistake that the person did not mention, no run succeeds with either robot (\n{E5.many.ifwrong.n} runs each). Asking the VLM to rewrite its plan after a
reply, or to look again after every step, does not help overall (Appendix~\ref{app:analyses}).

\begin{table}[t]
  \centering
  \caption{Fast-RUA drives the arm, and the person changes the request. Runs out of 300.}
  \label{tab:native}
  \footnotesize
  \begin{tabular}{@{}lrrr@{}}
    \toprule
    & Fast-RUA alone & Silent & \DuoRUA{} \\
    \midrule
    On time & \n{E6.alone.ok} & \n{E6.silent.ok} & \n{E6.duo.ok} \\
Finished, also late & \n{E6.alone.late} & \n{E6.silent.late} & \n{E6.duo.late} \\
Picked up a wrong item & \n{E6.alone.old} & \n{E6.silent.old} & \n{E6.duo.old} \\
Person spoke & \n{E6.alone.spoke} & \n{E6.silent.spoke} & \n{E6.duo.spoke} \\
Agenda corrected & -- & \n{E6.silent.edited} & \n{E6.duo.edited} \\
\quad while still carrying the item before & -- & \n{E6.silent.held} & \n{E6.duo.held} \\
 
    \bottomrule
  \end{tabular}
\end{table}

\head{Writing its own motion.} In its own harness Fast-RUA writes Python over many turns: it looks through two calibrated cameras, finds objects with SAM~3~\cite{sam3}, moves the arm, closes the gripper, reads the result, and tries again. We keep this harness, with its system prompt, tools and sandbox, and use the 27B model. \emph{Fast-RUA alone} handles the whole request in one session. It has no speech input, so we pass it the transcript of what the person says together with the next tool result. \emph{Silent} and \DuoRUA{} put mouth, ear and agenda around the same model. The model first lists the requested items, and the list becomes the agenda. Every step runs as its own session, which starts to look for the next item while the hand still carries the current one. The code can close the gripper only with a ticket, and an edit replaces the session of its step. In 150 starts the request has two items and the person replaces the second; in the
other 150 it has three, and the person swaps the last two. The clock charges each reply the time it takes on an idle GPU (Appendix~\ref{app:native}).

\DuoRUA{} is on time in \n{E6.duo.ok} of 300 runs, the silent robot in \n{E6.silent.ok} and Fast-RUA alone in \n{E6.alone.ok} (Table~\ref{tab:native}). The announcement is worth
\n{E6.help.abs} points \n{E6.help.ci}, and \DuoRUA{} is \n{E6.layer.abs} points \n{E6.layer.ci} ahead of the agent alone. That agent sees a correction after its running code has ended, and in \n{E6.alone.old} runs it picks up a wrong item. With the announcement the agenda is corrected \n{E6.sooner}\,s earlier (median), nearly always while the hand still carries the item before. The silent robot
is usually corrected when it already reaches for the outdated item, and it has to stop in \n{E6.silent.stopped} runs instead of \n{E6.duo.stopped}.

Most losses come after the correction. \DuoRUA{} ends with the right agenda in \n{E6.duo.right} runs, but does not finish \n{E6.duo.right.failed} of them. In \n{E6.duo.kept} of all
\n{E6.duo.failed} unfinished runs the cameras counted an item as placed that was not in the container, and in \n{E6.duo.product} the model picked up another product than the agenda asked for.
The arm also stands still for \n{E6.duo.still}\% of the time, mostly while the model writes. With three items only \n{E6.duo.items3} of 150 runs are therefore on time, against
\n{E6.silent.items3} for the silent robot and \n{E6.alone.items3} for Fast-RUA alone.

We also added the announcement to released agents, without agenda or ticket (Appendix~\ref{app:released}). With StreamRUA~\cite{streamrua}, run with Fast-RUA-9B
in place of its cloud model, \n{E12.released.stream.say} of \n{E12.released.n} runs end on time instead of \n{E12.released.stream}. LiveRUA~\cite{liverua} and
OmniRUA~\cite{omnirua} are almost never on time, with or without the sentence. An announcement helps when the agent can act on the answer.

\subsection{When Does It Fail?}
\label{sec:limits}

\begin{table}[t]
  \centering
  \caption{Harder conditions. On-time success in \%, difference in points with 95\% interval. In brackets: loudness (RMS, normally 0.060).}
  \label{tab:limits}
  \scriptsize
  \setlength{\tabcolsep}{3pt}
  \begin{tabular}{@{}lrrrl@{}}
    \toprule
    Condition & Starts & Silent & \DuoRUA{} & Difference \\
    \midrule
    Same starts, normal setting & 705 & \n{E7.normal.silent.pct} & \n{E7.normal.duo.pct} & \n{E7.normal.help} \n{E7.normal.help.ci} \\ \addlinespace[1.5pt]
Slower, less attentive people & 705 & \n{E7.shifted.silent.pct} & \n{E7.shifted.duo.pct} & \n{E7.shifted.help} \n{E7.shifted.help.ci} \\
Louder voice (0.080) & 235 & \n{E7.rms80.silent.pct} & \n{E7.rms80.duo.pct} & \n{E7.rms80.help} \n{E7.rms80.help.ci} \\
Quiet voice (0.020) & 235 & \n{E7.rms20.silent.pct} & \n{E7.rms20.duo.pct} & \n{E7.rms20.help} \n{E7.rms20.help.ci} \\
Very quiet voice (0.008) & 235 & \n{E7.rms8.silent.pct} & \n{E7.rms8.duo.pct} & \n{E7.rms8.help} \n{E7.rms8.help.ci} \\ \addlinespace[1.5pt]
Depth noise & \n{E7.noise.n} & \n{E7.noise.silent.pct} & \n{E7.noise.duo.pct} & \n{E7.noise.help} \n{E7.noise.help.ci} \\
Depth noise, calibration error & \n{E7.extrinsic.n} & \n{E7.extrinsic.silent.pct} & \n{E7.extrinsic.duo.pct} & \n{E7.extrinsic.help} \n{E7.extrinsic.help.ci} \\
Both twice as large & \n{E7.double.n} & \n{E7.double.silent.pct} & \n{E7.double.duo.pct} & \n{E7.double.help} \n{E7.double.help.ci} \\
 
    \bottomrule
  \end{tabular}
\end{table}

\head{Harder conditions.} Table~\ref{tab:limits} makes one condition at a time harder. With slower and less attentive people both robots get worse, and the announcement
becomes more valuable (\n{E7.shifted.help.abs} points). A very quiet voice, at about an eighth of the normal loudness, is out of reach for our ear.
\emph{Depth noise} gives the depth images the noise of a RealSense D435 as
measured in~\cite{d435noise}, with 1\% of the pixels missing. \emph{Calibration error} also shifts and turns each camera by 2\,mm and
0.15\textdegree{}, and the last row doubles everything. Depth noise costs \DuoRUA{} \n{E7.noise.loss.abs} points \n{E7.noise.loss.abs.ci}. The last row costs another \n{E7.double.loss.abs} points \n{E7.double.loss.abs.ci}, because the fingers miss and the eyes overlook more objects.

Appendix~\ref{app:conditions} changes the voice, the room and the person further. The announcement also helps with 30 other synthetic voices, with a distant
speaker, and most of all with someone who does not watch the arm (\n{E12.person.away.duo} of 300 runs on time against \n{E12.person.away.silent}). When language models play the person and choose their own words, the announcement adds
\n{E12.lm.qwen.help.abs} points with Qwen3-4B and \n{E12.lm.phi.help.abs} with Phi-4-mini, and nothing with SmolLM3-3B. The last two name what they want in less than half of their replies to \DuoRUA{}, and with Phi-4-mini wrong grasps
become more frequent.

\begin{figure}[t]
  \centering
  \includegraphics[width=\columnwidth]{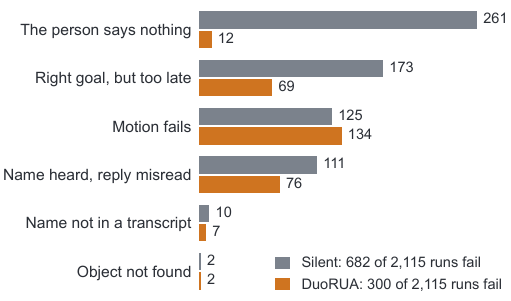}
  \caption{\textbf{Why runs fail.} One cause per failed run of the main comparison.}
  \label{fig:failures}
\end{figure}

\head{Causes of failure.} \DuoRUA{} fails in \n{E1.duo.failed} of \n{E1.n} runs of the main comparison and the silent robot in
\n{E1.silent.failed} (Fig.~\ref{fig:failures}). The largest cause for the silent robot is a person who says nothing
(\n{E1.silent.mute} runs), which the announcement reduces to \n{E1.duo.mute}. The largest cause for \DuoRUA{} is the hand: in \n{E1.duo.hand} runs
the grasp or the placement fails, \n{E1.duo.books.hand} of them with a book that has to go into a narrow compartment. In \n{E1.duo.late} runs it has the right goal but ends too late. The robot does not follow the person in \n{E1.duo.misheard} runs. In \n{E1.duo.named} of them the name is in one
of the two transcripts, so reading the reply is a larger problem than hearing it. In tasks with several steps, a grasp or a placement fails in \n{E2.duo.hand} of the \n{E2.duo.failed} failures, and the agenda gets a wrong edit in \n{E2.duo.misedit}. An order for someone else is still followed in \n{E4.obeyed.duo} of 235 runs.

\section{Limitations}
\label{sec:limitations}

The people in our tests are simulated, and the size of the effects depends on their assumed reaction time and attention. Real people gave faster and more frequent feedback
when a robot reminded them before it changed its behaviour, and not after~\cite{candon}. A user study has to show how often they correct an announcing robot and whether they find it useful.
In most tests the first choice is wrong by design; Sec.~\ref{sec:when} gives the gain for lower error rates and for choices that a VLM made.

All success rates come from simulated robots and images, and we are progressively adding real-robot experiments beyond the two runs of Fig.~\ref{fig:real}. The robot knows only products
that were in its labelled images, and the grasp tool assumes a parallel gripper, rigid objects and a flat table. When Fast-RUA writes the motion itself, more than two thirds of the runs are still late or unfinished (Sec.~\ref{sec:native}).

\section{Conclusion}

\DuoRUA{} says its next step first, and the person can interrupt it at any moment while it talks and moves. In our simulated study this sentence was worth more than a perfect ear, because it reaches
people who would have spoken too late or not at all. It pays when it comes early enough and when the robot can be wrong. It also makes people talk while the robot is still talking, so a robot that speaks first should keep listening, or stop and wait for the answer.

\bibliographystyle{IEEEtran}
\bibliography{refs}

\appendix
\begin{table}[b]
  \centering
  \caption{Parameters of the simulated people.}
  \label{tab:people}
  \footnotesize
  \begin{tabular}{@{}lll@{}}
    \toprule
    & Main & Slower, less attentive \\
    \midrule
    Attends to an utterance & 0.85 & 0.60 \\
    Attends to the motion & 0.90 & 0.70 \\
    Delay before a reply & 0.70--1.50\,s & 1.10--2.60\,s \\
    Answers a question & 1.00 & 0.85 \\
    Repeats a correction & once & twice \\
    \bottomrule
  \end{tabular}
\end{table}

\begin{table*}[t]
  \centering
  \caption{On-time success by kind of reply in \%, difference in points with 95\% interval. One arm: 235 starts per row. Two arms: the \n{E11.stop.n} of
  \n{E11.starts} starts in which the person spoke to both robots.}
  \label{tab:replies}
  \footnotesize
  \begin{tabular}{@{}llrrl@{}}
    \toprule
    Reply & Test sentence & Silent & \DuoRUA{} & Difference \\
    \midrule
    \multicolumn{5}{@{}l}{\emph{Corrections, spoken when the person notices the mistake}} \\
Correction & ``Wait, the milk instead.'' & \n{E4.redirect.silent.pct} & \n{E4.redirect.duo.pct} & \n{E4.redirect.help} \n{E4.redirect.help.ci} \\
Name only & ``Please grab the milk.'' & \n{E4.bare.silent.pct} & \n{E4.bare.duo.pct} & \n{E4.bare.help} \n{E4.bare.help.ci} \\
Change of mind in mid-sentence & ``Hold on, the butter, no, the milk.'' & \n{E4.repair.silent.pct} & \n{E4.repair.duo.pct} & \n{E4.repair.help} \n{E4.repair.help.ci} \\
Polite correction & ``I'd prefer the milk instead.'' & \n{E4.soft.silent.pct} & \n{E4.soft.duo.pct} & \n{E4.soft.help} \n{E4.soft.help.ci} \\
By position & ``Grab the bottle behind the milk.'' & \n{E4.relation.silent.pct} & \n{E4.relation.duo.pct} & \n{E4.relation.help} \n{E4.relation.help.ci} \\
The other one & ``The other one, thanks.'' & \n{E4.other.silent.pct} & \n{E4.other.duo.pct} & \n{E4.other.help} \n{E4.other.help.ci} \\
Rejection & ``No, that's wrong.'' & \n{E4.reject.silent.pct} & \n{E4.reject.duo.pct} & \n{E4.reject.help} \n{E4.reject.help.ci} \\
\midrule
\multicolumn{5}{@{}l}{\emph{Other replies, spoken at a random moment that is the same for both robots}} \\
Stop & ``Hold still.'' & \n{E4.stop.silent.pct} & \n{E4.stop.duo.pct} & \n{E4.stop.help} \n{E4.stop.help.ci} \\
Slower & ``Move slower, please.'' & \n{E4.slow.silent.pct} & \n{E4.slow.duo.pct} & \n{E4.slow.help} \n{E4.slow.help.ci} \\
Stop, then go on & ``Yes, keep going.'' & \n{E4.go.silent.pct} & \n{E4.go.duo.pct} & \n{E4.go.help} \n{E4.go.help.ci} \\
Question & ``What are you picking up?'' & \n{E4.question.silent.pct} & \n{E4.question.duo.pct} & \n{E4.question.help} \n{E4.question.help.ci} \\
Hush & ``Hush, go on.'' & \n{E4.quiet.silent.pct} & \n{E4.quiet.duo.pct} & \n{E4.quiet.help} \n{E4.quiet.help.ci} \\
Confirmation & ``Correct, that one.'' & \n{E4.confirm.silent.pct} & \n{E4.confirm.duo.pct} & \n{E4.confirm.help} \n{E4.confirm.help.ci} \\
Agreement that names the goal & ``Yes, the milk is fine.'' & \n{E4.agreement.silent.pct} & \n{E4.agreement.duo.pct} & \n{E4.agreement.help} \n{E4.agreement.help.ci} \\
Aside & ``Lena, would you mind opening the door?'' & \n{E4.aside.silent.pct} & \n{E4.aside.duo.pct} & \n{E4.aside.help} \n{E4.aside.help.ci} \\
Order for someone else & ``Alice, please bring me the milk.'' & \n{E4.addressed.silent.pct} & \n{E4.addressed.duo.pct} & \n{E4.addressed.help} \n{E4.addressed.help.ci} \\
Remark & ``He dashed to catch the bus.'' & \n{E4.report.silent.pct} & \n{E4.report.duo.pct} & \n{E4.report.help} \n{E4.report.help.ci} \\
Request not to stop & ``Don't halt, carry on!'' & \n{E4.negated.silent.pct} & \n{E4.negated.duo.pct} & \n{E4.negated.help} \n{E4.negated.help.ci} \\
\midrule
Two arms: stop & ``Freeze now.'' & \n{E11.stop.silent.pct} & \n{E11.stop.duo.pct} & \n{E11.stop.help} \n{E11.stop.help.ci} \\
Two arms: stop, then go on & ``You may carry on now.'' & \n{E11.go.silent.pct} & \n{E11.go.duo.pct} & \n{E11.go.help} \n{E11.go.help.ci} \\
Two arms: confirmation & ``That's the correct one.'' & \n{E11.confirm.silent.pct} & \n{E11.confirm.duo.pct} & \n{E11.confirm.help} \n{E11.confirm.help.ci} \\
Two arms: aside & ``Chris, would you help me carry the bags?'' & \n{E11.aside.silent.pct} & \n{E11.aside.duo.pct} & \n{E11.aside.help} \n{E11.aside.help.ci} \\
 
    \bottomrule
  \end{tabular}
\end{table*}

\begin{table}[t]
  \centering
  \caption{The main comparison in both versions of this paper. On-time success in \%, differences in points with 95\% interval. The version 1 columns use its
  robot, person and scoring. Object positions come mostly from the simulator in \emph{Published} and \emph{No mugs}, and from depth images in
  \emph{Depth}, where the robot still knew which objects were in the scene and where they usually stand.}
  \label{tab:changes}
  \scriptsize
  \setlength{\tabcolsep}{3pt}
  \begin{tabular}{@{}lrrrr@{}}
    \toprule
    & \multicolumn{3}{c}{Version 1} & This \\
    \cmidrule(lr){2-4}
    & Published & No mugs & Depth & version \\
    \midrule
    Silent & \n{v1.silent.pct} & \n{v1x.silent.pct} & \n{cam1.silent.pct} & \n{E1.silent.pct} \\
    \DuoRUA{} & \n{v1.duo.pct} & \n{v1x.duo.pct} & \n{cam1.duo.pct} & \n{E1.duo.pct} \\
    Silent, ideal ear & \n{v1.silent.ideal.pct} & \n{v1x.silent.ideal.pct} & \n{cam1.silent.ideal.pct} & \n{E1.silent.ideal.pct} \\
    \DuoRUA{}, ideal ear & \n{v1.duo.ideal.pct} & \n{v1x.duo.ideal.pct} & \n{cam1.duo.ideal.pct} & \n{E1.duo.ideal.pct} \\
    \midrule
    \DuoRUA{} $-$ silent & \n{v1.help} & \n{v1x.help} & \n{cam1.help} & \n{E1.help} \\
    & \n{v1.help.ci} & \n{v1x.help.ci} & \n{cam1.help.ci} & \n{E1.help.ci} \\
    \addlinespace[1.5pt]
    \DuoRUA{} $-$ silent, ideal ear & \n{v1.swap} & \n{v1x.swap} & \n{cam1.swap} & \n{E1.swap} \\
    & \n{v1.swap.ci} & \n{v1x.swap.ci} & \n{cam1.swap.ci} & \n{E1.swap.ci} \\
    \addlinespace[1.5pt]
    Both with the ideal ear & \n{v1.help.ideal} & \n{v1x.help.ideal} & \n{cam1.help.ideal} & \n{E1.help.ideal} \\
    & \n{v1.help.ideal.ci} & \n{v1x.help.ideal.ci} & \n{cam1.help.ideal.ci} & \n{E1.help.ideal.ci} \\
    \bottomrule
  \end{tabular}
\end{table}

\subsection{Changes From Version 1}
\label{app:changes}

All results of this version are new and use cameras only. We also corrected four mistakes in our setup.

\head{Corrections to our setup.} First, the person could not see one kind of wrong choice. In one scene the six goals are three mugs times two plates, and two goals with the same mug share their path. The simulated person compared the hand with all six paths one by one, so they never noticed a wrong mug and never spoke to the silent robot, in \n{v1.mugs} of the \n{n} starts of the main comparison. In \n{v1.mugs.wrong} of them the mug was visibly wrong. The person now compares groups of goals that look alike. Without this scene, the gain
of the announcement in version 1 falls from \n{v1.help.abs} to \n{v1x.help.abs} points (Table~\ref{tab:changes}). A silent robot with an ideal
ear is then \n{v1x.swap.abs} points ahead of \DuoRUA{}, so version 1 did not support our statement that the sentence is worth about as much as a perfect ear.

Second, the silent robot did not understand \say{not that one}. The ear resolved \say{that one} only against the last announcement, so a robot
that had announced nothing ignored the reply, in \n{v1.lost} starts. It was on time in \n{v1.lost.silent} of them,
and \DuoRUA{} in \n{v1.lost.duo}. \say{That one} now means the object that the hand is going for.

Third, we counted replies that were never spoken. Every reply waited until the person had noticed the wrong choice. In \n{v1.mute.of} runs of the silent robot this never happened, and the missing stop or question counted as a failure of the robot. With one arm, replies that correct nothing now come at a random moment that is the same for every robot, and the deadline waits while the person makes the robot
wait.

Fourth, we left the silent robot out of the comparison with half-duplex. In the \n{v1.over} runs in which the person spoke over the announcement, \DuoRUA{} was on time in \n{v1.over.duo} and the half-duplex robot in \n{v1.over.half}. The same people spoke to the silent robot at the same moment, because they had seen the motion, and it was on time in \n{v1.over.silent}. We now report all three robots.

\head{Positions from cameras.} The column \emph{Depth} of Table~\ref{tab:changes} changes only where the object positions of version 1 come from. With depth images \DuoRUA{} loses
\n{cam1.shift.duo.abs} points \n{cam1.shift.duo.abs.ci}, and the silent robot does not change measurably (\n{cam1.shift.silent} points
\n{cam1.shift.silent.ci}).

\head{A new robot.} The robot of this version says the name of the object first, listens to every sentence a second
time, and grasps and carries faster. Both robots are on time more often than in version 1,
and \DuoRUA{} is now ahead of a silent robot with an ideal ear.

In version 1 the grasp height, the wrist angle and the release point were set by hand for each kind of product. We first repeated the whole study that way with cameras only and an ear that often misread orders for someone else and positions such as \say{behind the milk}. There \DuoRUA{} was on time in \n{preset.duo.pct}\% and the silent robot in \n{preset.silent.pct}\% of the
main comparison. We then replaced hand and ear on development starts, froze code, starts, voices and sentences, and ran everything again on the same test starts. With the general tool of Sec.~\ref{sec:system} and the corrected ear, they reach \n{E1.duo.pct}\%
and \n{E1.silent.pct}\%. The general tool costs success, mostly with books, cans and cartons, but the gain of the announcement stays (\n{preset.help} points before,
\n{E1.help} now). The two-arm robot has its own hand and was not affected by this change.

\subsection{Simulated People, Learned Mouth, Eyes and Grasps}
\label{app:policy}

Table~\ref{tab:people} gives the parameters of the simulated people. Attention to speech is drawn anew for every utterance, attention to the motion once
per run. The delay runs from noticing a wrong goal to the first sample of the reply.

The learned speaking policy of Table~\ref{tab:others} and Fig.~\ref{fig:links} comes from version 1. It decides every 50\,ms whether to stay quiet, announce a step, or remind the person of it, from how sure the robot is, the time left, and what was said and heard. It was trained by
replaying development episodes with a different action at one tick, with one point for success on time, minus one for a
wrong commitment, and minus a price per second of speech. In these episodes object positions came from the simulator.

\head{How the robot finds objects.} The robot takes the table and its own arm out of the depth images and splits what is left into clusters. A random forest over the colours and
the shape of a cluster gives it one name from the catalogue, or none if nothing fits, and a shape template refines the position. The catalogue was fitted once on labelled development scenes. On \n{bank.dev.images} development images the robot names \n{bank.dev.found} of
\n{bank.dev.objects} objects correctly, with a median position error of \n{bank.error}\,mm and a largest one of
\n{bank.error.max}\,mm. In the \n{E1.n} test starts it misses an object that the task needs \n{bank.missing} times. The first look takes \n{bank.look.ms}\,ms.

\head{How it grasps and releases.} For a pick, the tool tries closing lines at all wrist angles in steps of 5\textdegree{}, across the whole
object and across a rim or a handle. A line stays in if the part between the fingers fits the opening, if fingers and palm are free on
the way in, and if the surfaces on both sides face the fingers. One score then ranks the lines by contact area, distance to the centre,
free space and wrist turn. If the cameras see only one side, the tool completes the shape with a box, a
cylinder or a mirror image. For a place it looks for the spot in the target region where the carried object and the open fingers have the most
room, and releases just above the support that it has measured. Drawers are pulled along the front that the depth shows. With the product names hidden from the tool, the
motion stays the same.

\subsection{Replies by Kind and Logged Runs}
\label{app:replies}

\begin{figure*}[t]
  \centering
  \includegraphics[width=\textwidth]{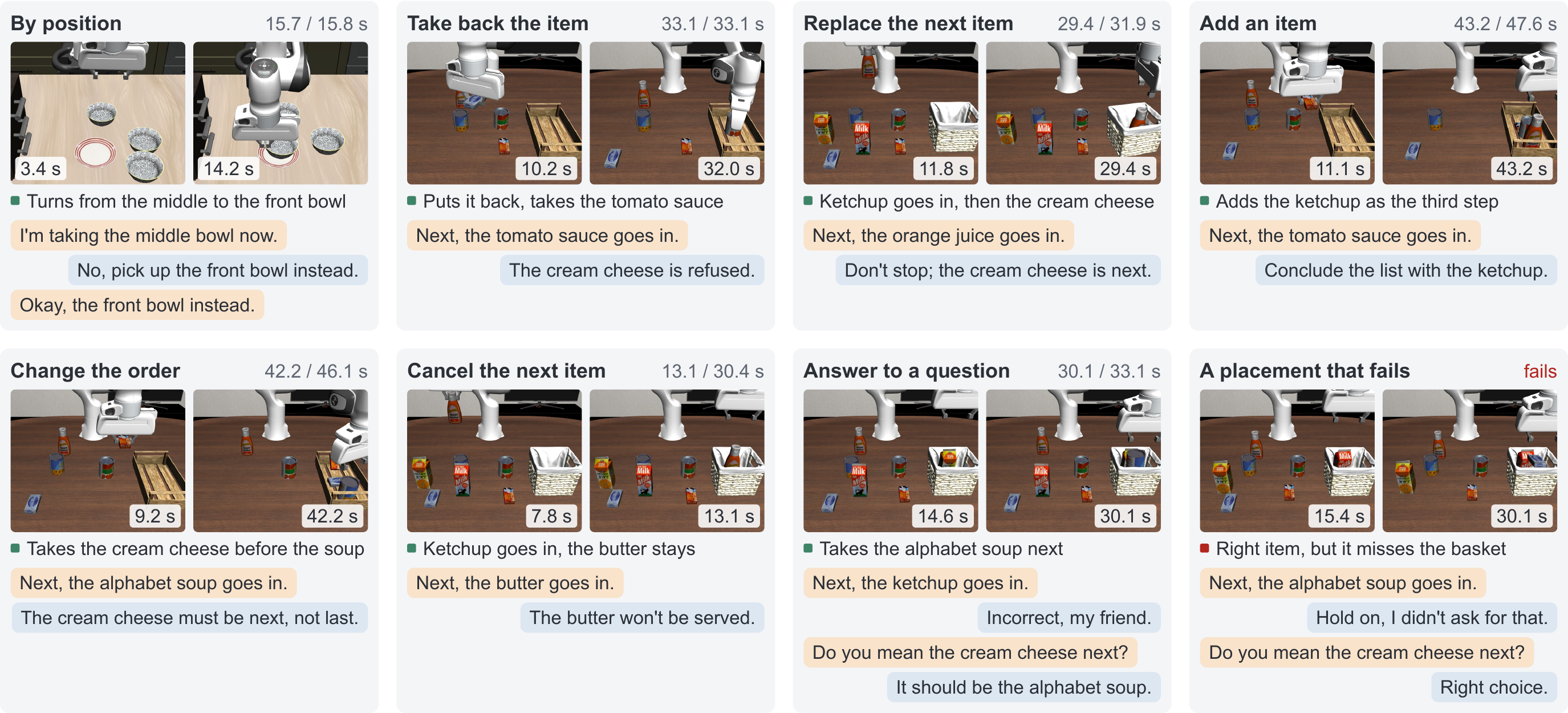}
  \caption{\textbf{Eight logged runs of \DuoRUA{}} with different replies. Left image: the person starts to speak. Right: the
  result. Orange: the robot. Blue: the person. Corner: end of the run and its deadline. Some words of the robot are left out. In the last run the item misses the basket.}
  \label{fig:gallery}
\end{figure*}

Table~\ref{tab:replies} lists all 18 kinds of reply with one arm and all four with two. With two arms, a reply comes only after the person has noticed what the
robot is about to do. In \n{E11.mute.silent} of the \n{E11.starts} starts per kind they never spoke to the silent robot, and in
\n{E11.mute.duo} not to \DuoRUA{} either; the table leaves these starts out. Fig.~\ref{fig:gallery} shows logged runs.

\subsection{Additional Analyses}
\label{app:analyses}

\begin{figure}[t]
  \centering
  \includegraphics[width=\columnwidth]{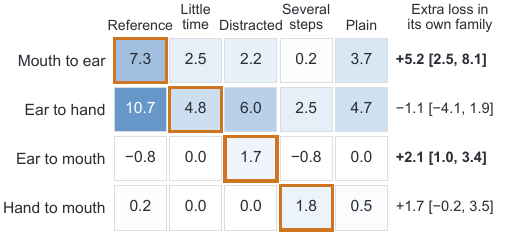}
  \caption{\textbf{One message cut at a time.} Points of on-time success lost, \n{E9.cell} pairs per cell. Orange frame: the
  family built for that message. Right: loss there minus the mean loss in the other families, with 95\% interval.}
  \label{fig:links}
\end{figure}

\head{Which messages carry the interaction.} We cut one message between mouth, ear and hand at a time and keep everything else, on five families of starts. Four families were each built so that one message
should decide the outcome: replies that point to the last sentence, little time, a distracted person, and several steps of
different length. The fifth has plain corrections. These runs use the learned speaking policy of Appendix~\ref{app:policy}, because the simple
rule does not read the two messages that go to the mouth.

The first words are the most useful message (Fig.~\ref{fig:links}): if the hand has to wait for the end of the
sentence, \n{E9.ear_hand.all.abs} points are lost over all families. What the robot has just said matters to the ear when a reply points to it
(\n{E9.mouth_ear} extra points \n{E9.mouth_ear.ci}). The silence of the person helps the mouth a little
when the person is distracted. For the time that is left to the mouth, the interval includes zero (\n{E9.hand_mouth.ci}). The two messages to the mouth change the result by \n{E9.hand_mouth.all.abs} points or less, so a simple mouth is enough.

\head{All steps in one sentence.} The robot can also say the whole order when it starts. \DuoRUA{} then ends \n{E14.duo} of
\n{E14.n} edits on time, the turn-taking robot \n{E14.turn}, and the silent robot \n{E14.silent} (\n{E14.help} points \n{E14.help.ci}). With one step at a time it is \n{E2.duo}. The half-duplex robot loses little here (\n{E14.half}), because
nobody speaks during the long sentence.

\head{Rewriting the plan after a reply.} We let both models rewrite their remaining calls whenever our rules find no clear
correction, and after every sentence in tasks with several steps. The hand keeps gliding meanwhile and may not grasp.
On the 470 one-step starts of Table~\ref{tab:planner}, now with a wrong first choice and a clear correction, \n{E5.clear.small.new} runs end on time with
Qwen3-VL-2B and \n{E5.clear.large.new} with Fast-RUA-9B, against \n{E5.clear.large.rules} with our rules alone. In 141 starts people say
something that is no order for the robot. There the models change the goal in \n{E5.noise.small.changed} and \n{E5.noise.large.changed} runs, and on-time success falls from
\n{E5.noise.large.rules} to \n{E5.noise.small.new} and \n{E5.noise.large.new}. On 60 simple edits of a longer agenda it falls from \n{E5.easy.small.rules}
to \n{E5.easy.small.new} (small) and from \n{E5.easy.large.rules} to \n{E5.easy.large.new} (large). Requests that need the whole
agenda, such as \say{leave out the last one}, mostly fail with and without rewriting (at most \n{E5.hard.large.new} of 120).

\head{Looking again after every step.} On 120 other starts we show Fast-RUA-9B a new image after every step, with a line of text in which our
depth check says where the last item is, and let it answer with the next call. An answer that comes after a newer edit of the
person is dropped. With one look \n{E5.look.once.duo} runs of \DuoRUA{} and \n{E5.look.once.silent} of
the silent robot end on time, with a look after every step \n{E5.look.look.duo} and \n{E5.look.look.silent}. With a deadline 2\,s
later, the numbers would be almost equal (\n{E5.look.look.duo.plus2} and \n{E5.look.look.silent.plus2}): in these scenes nothing moves by itself, and the extra looks lead to no better decisions. 

\head{A second look through the wrist camera.} In the setting of Table~\ref{tab:vision} we let the VLM look again through
the wrist camera while the arm approaches, and the robot corrects itself aloud if the VLM changes its mind. This hurts: the second choice is right in \n{E8.small.second.pct}\%
(Qwen3-VL-2B) and \n{E8.large.second.pct}\% (Fast-RUA-9B) of the starts, less often than the first (\n{E8.small.first.pct} and
\n{E8.large.first.pct}\%). The robot acted on it in \n{E8.wrist.revised} of \n{E8.wrist.n} runs. It gave up a right choice in
\n{E8.wrist.spoiled} of them and repaired a wrong one in \n{E8.wrist.repaired}.

\head{Training for edits.} The adapter that proposes edits (Sec.~\ref{sec:system}) was trained on development dialogues only. On the
\n{E2.n} edits of Sec.~\ref{sec:duplex}, the untrained Fast-RUA-9B writes no edit in the format that our agenda accepts
(\n{E12.adapter.base.valid} of \n{E12.adapter.base.calls}), and \n{E12.adapter.base} runs end on time without its help. With the adapter,
\n{E12.adapter.trained.valid} of \n{E12.adapter.trained.calls} edits are valid and \n{E12.adapter.trained} runs end on time. In both
cases the model also words the announcement. The fixed wording of our mouth does better, \n{E12.adapter.duo}, and without the second
pass of the ear it reaches \n{E12.adapter.first}.

\head{The clock of Fast-RUA-9B.} The time charged for this model comes from a fit to 200 calls, some of which were probably slowed
down by other work on the GPU. We estimate that a written plan is charged 0.1 to 0.25\,s too much, and a ranking of the
objects, which needs one token, may be charged 0.1 to 0.2\,s too little. All robots that use the same answer pay the same time.

\subsection{More Voices, Rooms and People}
\label{app:conditions}

\head{Voices, rooms and habits.} Table~\ref{tab:conditions} uses the same 300 starts of the main comparison in every row and changes one thing. The person
speaks with one of 30 voices of a second synthesiser. The announcement gains 9 to 20 points in seven of the 11 conditions listed, and \n{E12.person.away.help.abs} when the person does not watch the arm. It gains nothing when the person never attends to
speech, names the goal before the robot has said anything, or when the microphone picks up an echo of the robot that its filter does not know.

\begin{table}[t]
  \centering
  \caption{Other voices, rooms and habits. Runs on time out of 300, difference in points with 95\% interval.}
  \label{tab:conditions}
  \scriptsize
  \setlength{\tabcolsep}{3pt}
  \begin{tabular}{@{}lrrl@{}}
    \toprule
    Condition & Silent & \DuoRUA{} & Difference \\
    \midrule
    30 other synthetic voices & \n{E12.person.reference.silent} & \n{E12.person.reference.duo} & \n{E12.person.reference.help} \n{E12.person.reference.help.ci} \\
Whisper & \n{E12.person.whisper.silent} & \n{E12.person.whisper.duo} & \n{E12.person.whisper.help} \n{E12.person.whisper.help.ci} \\
Distant speaker, reverberant & \n{E12.person.far.silent} & \n{E12.person.far.duo} & \n{E12.person.far.help} \n{E12.person.far.help.ci} \\
Unknown echo of the robot & \n{E12.person.echo.silent} & \n{E12.person.echo.duo} & \n{E12.person.echo.help} \n{E12.person.echo.help.ci} \\
\addlinespace[1.5pt]
Always attends to speech & \n{E12.person.attentive.silent} & \n{E12.person.attentive.duo} & \n{E12.person.attentive.help} \n{E12.person.attentive.help.ci} \\
Attends to speech half the time & \n{E12.person.half.silent} & \n{E12.person.half.duo} & \n{E12.person.half.help} \n{E12.person.half.help.ci} \\
Never attends to speech & \n{E12.person.deaf.silent} & \n{E12.person.deaf.duo} & \n{E12.person.deaf.help} \n{E12.person.deaf.help.ci} \\
Does not watch the arm & \n{E12.person.away.silent} & \n{E12.person.away.duo} & \n{E12.person.away.help} \n{E12.person.away.help.ci} \\
Reacts three times more slowly & \n{E12.person.slow.silent} & \n{E12.person.slow.duo} & \n{E12.person.slow.help} \n{E12.person.slow.help.ci} \\
Speaks only once & \n{E12.person.once.silent} & \n{E12.person.once.duo} & \n{E12.person.once.help} \n{E12.person.once.help.ci} \\
Names the goal at the start & \n{E12.person.early.silent} & \n{E12.person.early.duo} & \n{E12.person.early.help} \n{E12.person.early.help.ci} \\
 
    \bottomrule
  \end{tabular}
\end{table}

\head{Language models as the person.} Qwen3-4B~\cite{qwen3}, SmolLM3-3B~\cite{smollm3} and Phi-4-mini~\cite{phi4mini} play the person. The model knows the wish. It is told
which object the person has heard the robot name, or which wrong one the arm is visibly going for, and decides whether to speak and what
to say, at most once per run. Table~\ref{tab:models} has three settings. In the first, the first choice is wrong and
the model can speak only after it has heard or seen something. The announcement then adds \n{E12.lm.qwen.help.abs} points
\n{E12.lm.qwen.help.ci} with Qwen3, \n{E12.lm.phi.help.abs} points \n{E12.lm.phi.help.ci} with Phi-4-mini, and nothing with SmolLM3
(\n{E12.lm.smol.help} points \n{E12.lm.smol.help.ci}), while wrong grasps rise by \n{E12.lm.phi.harm.abs} points
\n{E12.lm.phi.harm.ci} with Phi-4-mini. The last two speak up more often when the robot has spoken, but only
\n{E12.lm.smol.duo.named} of \n{E12.lm.smol.duo.said} and \n{E12.lm.phi.duo.named} of \n{E12.lm.phi.duo.said} of their
replies name the goal, against \n{E12.lm.qwen.duo.named} of \n{E12.lm.qwen.duo.said} with Qwen3. In the second, the first choice is right. Unlike our simulated person, the models often speak even then. The announcement helps with all three, and the robot
misreads fewer replies (\n{E12.lm.qwen.right.duo.misread} instead of \n{E12.lm.qwen.right.silent.misread},
\n{E12.lm.smol.right.duo.misread} instead of \n{E12.lm.smol.right.silent.misread}, and \n{E12.lm.phi.right.duo.misread} instead
of \n{E12.lm.phi.right.silent.misread}). In the third, the model may also speak at the very start. Then SmolLM3 and
Phi-4-mini nearly always do, and the announcement comes too late to change much.

\begin{table}[t]
  \centering
  \caption{Language models as the person, 235 starts per row. On time and wrong in \%, difference in on-time success in points with 95\% interval.}
  \label{tab:models}
  \scriptsize
  \setlength{\tabcolsep}{2.6pt}
  \begin{tabular}{@{}lrrrrl@{}}
    \toprule
    & \multicolumn{2}{c}{On time} & \multicolumn{2}{c}{Wrong} & \\
    \cmidrule(lr){2-3}\cmidrule(lr){4-5}
    Person & Silent & \DuoRUA{} & Silent & \DuoRUA{} & Difference \\
    \midrule
    \multicolumn{6}{@{}l}{\emph{Wrong first choice, speaks after noticing}} \\
Qwen3-4B & \n{E12.lm.qwen.silent.pct} & \n{E12.lm.qwen.duo.pct} & \n{E12.lm.qwen.silent.wrong.pct} & \n{E12.lm.qwen.duo.wrong.pct} & \n{E12.lm.qwen.help} \n{E12.lm.qwen.help.ci} \\
SmolLM3-3B & \n{E12.lm.smol.silent.pct} & \n{E12.lm.smol.duo.pct} & \n{E12.lm.smol.silent.wrong.pct} & \n{E12.lm.smol.duo.wrong.pct} & \n{E12.lm.smol.help} \n{E12.lm.smol.help.ci} \\
Phi-4-mini & \n{E12.lm.phi.silent.pct} & \n{E12.lm.phi.duo.pct} & \n{E12.lm.phi.silent.wrong.pct} & \n{E12.lm.phi.duo.wrong.pct} & \n{E12.lm.phi.help} \n{E12.lm.phi.help.ci} \\
\addlinespace[1.5pt]
\multicolumn{6}{@{}l}{\emph{Right first choice}} \\
Qwen3-4B & \n{E12.lm.qwen.right.silent.pct} & \n{E12.lm.qwen.right.duo.pct} & \n{E12.lm.qwen.right.silent.wrong.pct} & \n{E12.lm.qwen.right.duo.wrong.pct} & \n{E12.lm.qwen.right.help} \n{E12.lm.qwen.right.help.ci} \\
SmolLM3-3B & \n{E12.lm.smol.right.silent.pct} & \n{E12.lm.smol.right.duo.pct} & \n{E12.lm.smol.right.silent.wrong.pct} & \n{E12.lm.smol.right.duo.wrong.pct} & \n{E12.lm.smol.right.help} \n{E12.lm.smol.right.help.ci} \\
Phi-4-mini & \n{E12.lm.phi.right.silent.pct} & \n{E12.lm.phi.right.duo.pct} & \n{E12.lm.phi.right.silent.wrong.pct} & \n{E12.lm.phi.right.duo.wrong.pct} & \n{E12.lm.phi.right.help} \n{E12.lm.phi.right.help.ci} \\
\addlinespace[1.5pt]
\multicolumn{6}{@{}l}{\emph{Wrong first choice, may speak at once}} \\
Qwen3-4B & \n{E12.lm.qwen.free.silent.pct} & \n{E12.lm.qwen.free.duo.pct} & \n{E12.lm.qwen.free.silent.wrong.pct} & \n{E12.lm.qwen.free.duo.wrong.pct} & \n{E12.lm.qwen.free.help} \n{E12.lm.qwen.free.help.ci} \\
SmolLM3-3B & \n{E12.lm.smol.free.silent.pct} & \n{E12.lm.smol.free.duo.pct} & \n{E12.lm.smol.free.silent.wrong.pct} & \n{E12.lm.smol.free.duo.wrong.pct} & \n{E12.lm.smol.free.help} \n{E12.lm.smol.free.help.ci} \\
Phi-4-mini & \n{E12.lm.phi.free.silent.pct} & \n{E12.lm.phi.free.duo.pct} & \n{E12.lm.phi.free.silent.wrong.pct} & \n{E12.lm.phi.free.duo.wrong.pct} & \n{E12.lm.phi.free.help} \n{E12.lm.phi.free.help.ci} \\
 
    \bottomrule
  \end{tabular}
\end{table}

\head{Audio models as the ear.} On 235 starts of the main comparison an audio model replaces the whole ear. Qwen2-Audio~\cite{qwen2audio} reaches
\n{E7.audio.pct}\% and MiniCPM-o~4.5~\cite{minicpm}, used as a listener only, \n{E7.omni.pct}\%, against \n{E7.ear.pct}\% for our
ear. The differences are \n{E7.audio.diff.abs} points \n{E7.audio.diff.abs.ci} and \n{E7.omni.diff.abs} points
\n{E7.omni.diff.abs.ci} in favour of our ear, and wrong commitments rise from \n{E7.ear.wrong.pct}\% to \n{E7.audio.wrong.pct}\% and
\n{E7.omni.wrong.pct}\%. Neither model was trained for this task.

\subsection{Fast-RUA and Other Agents}
\label{app:native}
\label{app:released}

\head{Fast-RUA in its own harness.} We use Fast-RUA-27B-RL and the official harness (commit \texttt{5c2f02c}) with its system prompt for LIBERO, its two
tools and its sandbox. The reinforcement learning of this model used LIBERO. We add a fixed description of the appearance of each product to the task, for all robots alike.
The official harness removes the arm from the images with the simulator's segmentation; we replace this mask by one that is drawn from the
joint angles and a model of the arm. Our two robots are also told where in the container to put the item and what is already there. For all three robots, an
item counts as held if the fingers stay apart after closing. It counts as placed if the fingers have opened, a new RGB-D image no longer
shows it at its old place, and the container holds something new. The list may take two replies. A step may take 20 replies and 280 ticks of motion,
and Fast-RUA alone 60 replies and 280 ticks of motion per item. A run ends after 30 minutes at the latest.
The clock charges a reply by its length, with a formula fitted to 200 calls on an idle GPU. The median reply costs \n{E6.reply}\,s, and a search with
SAM~3 for one phrase 0.08\,s. What a session computes while the hand still carries the item before runs in parallel to the motion.

A run is on time if exactly the requested items are in the container, were first placed in the requested order,
and the hand is empty before the deadline. A wrong grasp that is repaired does not count as a failure.
The deadline is \n{E6.deadline}\,s for two and for three items, the time of the slowest successful run of Fast-RUA alone on 20 development starts without a
change of the request (\n{E6.dev.unchanged} succeed). On 60 other development starts with a change, the frozen version was on time in
\n{E6.dev.duo} (\DuoRUA{}), \n{E6.dev.silent} (silent) and \n{E6.dev.alone} runs (Fast-RUA alone).
In \n{E6.stuck.duo} test runs of \DuoRUA{} and \n{E6.stuck.silent} of the silent robot the arm never moved on after a stop. 

\begin{table}[t]
  \centering
  \caption{Released agents without and with our announcement. Runs out of \n{E12.released.n}, difference in points with 95\% interval.}
  \label{tab:released}
  \scriptsize
  \setlength{\tabcolsep}{3pt}
  \begin{tabular}{@{}lrrrrl@{}}
    \toprule
    & \multicolumn{2}{c}{Wrong item} & \multicolumn{3}{c}{On time} \\
    \cmidrule(lr){2-3}\cmidrule(l){4-6}
    Agent & As is & With & As is & With & Difference \\
    \midrule
    StreamRUA (Fast-RUA-9B) & \n{E12.released.stream.wrong} & \n{E12.released.stream.say.wrong} & \n{E12.released.stream} & \n{E12.released.stream.say} & \n{E12.released.stream.help} \n{E12.released.stream.help.ci} \\
LiveRUA, execution-aware & \n{E12.released.live.wrong} & \n{E12.released.live.say.wrong} & \n{E12.released.live} & \n{E12.released.live.say} & \n{E12.released.live.help} \n{E12.released.live.help.ci} \\
LiveRUA, binary & \n{E12.released.binary.wrong} & \n{E12.released.binary.say.wrong} & \n{E12.released.binary} & \n{E12.released.binary.say} & \n{E12.released.binary.help} \n{E12.released.binary.help.ci} \\
OmniRUA-9B & \n{E12.released.omni9.wrong} & \n{E12.released.omni9.say.wrong} & \n{E12.released.omni9} & \n{E12.released.omni9.say} & \n{E12.released.omni9.help} \n{E12.released.omni9.help.ci} \\
OmniRUA-27B, 4 bit & \n{E12.released.omni27.wrong} & \n{E12.released.omni27.say.wrong} & \n{E12.released.omni27} & \n{E12.released.omni27.say} & \n{E12.released.omni27.help} \n{E12.released.omni27.help.ci} \\
 
    \bottomrule
  \end{tabular}
\end{table}

\head{Released agents.} In the \n{E12.released.n} starts of Table~\ref{tab:released} the person asks for two or three items and then replaces one of two or changes the order of
three. The agents keep their released code, prompts, monitors and weights, and see only the same calibrated cameras as our robot. We connected the microphone. LiveRUA and StreamRUA move the arm with their own code. OmniRUA decides what to pick and place and leaves the motion to an adapter,
for which we use our grasp tool. LiveRUA comes with two monitors, one that knows what the arm is doing and a binary one. With
the exact words in place of recognised ones, the first of them is on time in \n{E12.released.live.true} run, so hearing is not its problem. The deadline is
67.65\,s for two items and 96.65\,s for three. In the version with the announcement the agent first lists the items, and the robot says
the next one once per run. With the sentence, StreamRUA picks up a wrong item in \n{E12.released.stream.say.wrong} runs instead of
\n{E12.released.stream.wrong}. The other agents rarely finish, and LiveRUA picks up wrong items more often. Without a deadline at most
\n{E12.released.live.done} of \n{E12.released.n} runs of any of these four would succeed.

\head{The benchmark of LiveRUA.} We also put our agenda in the place of the released monitor in its public benchmark,
with text instead of speech, the same Fast-RUA-27B planner on both sides, and without our grasp
tool. Our agenda reaches \n{E12.bench.fixed.duo.of} and the released monitor \n{E12.bench.fixed.live} (\n{E12.bench.fixed.diff} points
\n{E12.bench.fixed.diff.ci}). When the new instruction comes at a moment that depends on the motion, the numbers are \n{E12.bench.adaptive.duo} and
\n{E12.bench.adaptive.live} of \n{E12.bench.adaptive.n} (\n{E12.bench.adaptive.diff} points \n{E12.bench.adaptive.diff.ci}). With text, our agenda is no better.

\end{document}